\documentclass[twoside]{article}

\usepackage[preprint]{aistats2027}

\usepackage{amsmath, amssymb, amsthm}
\usepackage{mathtools}
\usepackage{natbib}
\usepackage{graphicx}
\usepackage{subcaption}
\usepackage{booktabs}
\usepackage{hyperref}
\usepackage{algorithm, algpseudocode}
\usepackage{microtype}

\newtheorem{theorem}{Theorem}
\newtheorem{lemma}[theorem]{Lemma}
\newtheorem{proposition}[theorem]{Proposition}
\newtheorem{corollary}[theorem]{Corollary}
\newtheorem{definition}{Definition}
\newtheorem{remark}{Remark}
\newtheorem{assumption}{Assumption}

\newcommand{\DP}{\mathrm{DP}}
\newcommand{\Dir}{\mathrm{Dir}}
\newcommand{\KL}{\mathrm{KL}}
\newcommand{\Var}{\mathrm{Var}}

\begin{document}

\runningtitle{Bounded-Memory Dirichlet Process Posterior Sampling}
\runningauthor{Sumit Vashishtha, Odalric-Ambrym Maillard}

\twocolumn[

\aistatstitle{Bounded-Memory Dirichlet Process Posterior Sampling: \\ Logarithmic Regret Where Parametric Approximations Stall}

\aistatsauthor{Sumit Vashishtha$^1$ \And Odalric-Ambrym Maillard$^2$}

\aistatsaddress{$^1$Institute of Cognitive Neurology and Dementia Research (IKND) \& \\
German Center for Neurodegenerative Diseases (DZNE), Magdeburg, Germany \\
$^2$Inria, Univ.\ Lille, CNRS, Centrale Lille, UMR 9198-CRIStAL, F-59000 Lille, France \\
\texttt{vash.sumit@gmail.com}, \quad \texttt{odalric.maillard@inria.fr}}
\vspace{-0.5em}
]

\begin{abstract}
Thompson Sampling achieves logarithmic frequentist regret in conjugate exponential families, yet real-world bandit rewards are often multimodal, heavy-tailed, or lack known support bounds. In these settings, parametric Laplace approximations frequently freeze on suboptimal arms, whereas Non-Parametric Thompson Sampling (NPTS) and full-history Dirichlet Process Posterior Sampling (DPPS) require linear $\mathcal{O}(t)$ per-step computation and, for NPTS, a known reward upper bound. We first clarify why Laplace-TS stalls: local inverse-Hessian curvature at a suboptimal mode underestimates tail uncertainty, causing unconditional linear regret on smooth non-concave likelihoods and exponential finite-horizon stalling on sparse-prior logistic bandits. We then propose and analyze a constant-time approximation of DPPS combining Vitter's without-replacement reservoir with finite stick-breaking truncation. Despite $\mathcal{O}(1)$ per-step time and memory, the policy preserves stochastic optimism at any truncation depth, recovers logarithmic $\mathcal{O}\big(\sum_{a \ne a^\star} \frac{\log T}{\Delta_a}\big)$ regret once reservoir capacity scales logarithmically with $T$, and contains NPTS as an exact one-atom limit. Centering reservoir draws around the exact running mean removes empirical subsampling bias in practice, eliminating arm starvation across multimodal, jackpot, and logistic benchmarks.
\end{abstract}

\section{INTRODUCTION}
\label{sec:intro}

Stochastic multi-armed bandits capture the classical tension between exploring uncertain actions and exploiting empirical leaders \citep{lattimore2020bandit}. Since its introduction by \citet{thompson1933likelihood}, Thompson Sampling (TS) has become a default baseline across sequential decision-making \citep{chapelle2011empirical, russo2018tutorial}, supported by finite-time analyses showing problem-dependent frequentist regret $\mathcal{O}\big(\sum_{a \ne a^\star}\frac{\log T}{\Delta_a}\big)$ in one-parameter conjugate models \citep{agrawal2012analysis, kaufmann2012thompson, agrawal2013further}. Outside textbook Bernoulli or Gaussian rewards, however, exact conjugate updates rarely exist: digital auction payoffs, clinical outcomes, and system latencies routinely combine zero-inflated outcomes with rare large payoffs or multimodal likelihood surfaces.

Two broad families of methods are used when exact posterior sampling is unavailable. The first fits a tractable parametric surrogate in parameter space, most commonly a Gaussian Laplace approximation centered at a maximum a posteriori (MAP) estimate with variance given by the inverse negative Hessian \citep{mackay2003information, bishop2006pattern, chapelle2011empirical, dumitrascu2018pg}. Although computationally light in low dimensions, Laplace-TS and related variational surrogates are known to freeze prematurely on suboptimal arms \citep{lu2017ensemble, phan2019thompson, mazumdar2020approximate, anand2025feelgood}. Because a Gaussian approximation only measures local curvature at a single mode, an unfavorable early sample or a secondary local maximum can collapse the surrogate variance at rate $\mathcal{O}(1/n)$ well below the runner-up arm, cutting off exploration.

The second family sidesteps parametric likelihoods altogether by placing nonparametric beliefs directly on the reward distribution. Non-Parametric Thompson Sampling (NPTS) \citep{riou2020bandit}, Dirichlet Sampling \citep{baudry2021optimism}, and Dirichlet Process Posterior Sampling (DPPS) \citep{vashishtha2025leveraging} reweight observed rewards on the simplex alongside prior pseudo-atoms, adapting naturally to skewness and multimodality. Yet this flexibility comes at a steep algorithmic price: at round $t$, resampling Dirichlet or stick-breaking weights over $N_a(t)$ past rewards costs $\mathcal{O}(t)$ time and memory per step, or $\mathcal{O}(T^2)$ total work over horizon $T$. In addition, NPTS concentrates all prior optimism on a single Dirac atom at a user-specified upper bound $B$; setting $B$ below the true maximum reward reintroduces arm starvation, while setting $B$ overly large slows concentration on suboptimal arms. Meanwhile, although \citet{vashishtha2025leveraging} introduced continuous base measures via full-history DPPS, their analysis addressed only Bayesian regret under unapproximated histories.

In this work, we ask whether distribution-space posterior sampling can operate in strictly constant $\mathcal{O}(1)$ time and memory per round while retaining frequentist logarithmic regret. Answering this question requires addressing both sides of the approximation problem:
\begin{enumerate}\itemsep=1pt\parsep=0pt
    \item \emph{Local curvature failure of Laplace-TS (Section~\ref{sec:laplace_failure}).} In Theorem~\ref{thm:laplace_failure}, we separate permanent mode trapping from finite-horizon stalling against a deterministic runner-up arm. On a well-specified, identifiable smooth bimodal Gaussian model---where exact Bayes-TS achieves logarithmic regret---local-mode Laplace-TS is trapped near a suboptimal mode across all pull counts with probability at least $0.8434$, incurring unconditional linear regret $\mathbb{E}[R(T)] = \Omega(\Delta T)$. On strictly concave logistic bandits, where the global mode is unique, we prove an explicit finite-horizon stalling bound over horizons exponential in an early pull window $m_0$, and explain why uniform variance inflation \citep{agrawal2013thompson, abeille2017linear, jaiswal2026posterior, perneczky2026variance} trades stalling against $\mathcal{O}((\log T)^2)$ over-exploration.
    \item \emph{Constant-time Approximated DPPS (Section~\ref{sec:dpps}).} We combine Vitter's $\mathcal{O}(1)$ without-replacement reservoir \citep{vitter1985random} of capacity $B_{\mathrm{batch}}$ with finite $\mathrm{GEM}(\alpha)$ stick-breaking truncation of depth $K_{\mathrm{prior}} \ge 1$, studying both an uncentered reservoir estimator and a running-mean control-variate estimator that preserves the exact empirical mean in $\mathcal{O}(1)$ time.
    \item \emph{Frequentist regret and prior-weight scaling (Section~\ref{sec:theory}).} We prove $K_{\mathrm{prior}}$-independent anti-concentration via Cantelli's inequality (Theorem~\ref{thm:dpps_anti_concentration}) and establish a finite-time frequentist regret bound for Uncentered Approximated DPPS (Theorem~\ref{thm:dpps_regret}) that recovers $\mathcal{O}\big(\sum_{a \ne a^\star} \frac{\log T}{\Delta_a}\big)$ once $B_{\mathrm{batch}} = \Omega(\log T / \Delta_{\min}^2)$ (Corollary~\ref{cor:batch_logarithmic}), while quantifying the $(\log T)^{3/2}$ overhead of unbounded Gaussian base measures. For the control-variate estimator (Proposition~\ref{prop:cv_dpps}), we prove conditional unbiasedness, near-exact variance preservation, and sharper suboptimal concentration, alongside a polynomial lower bound $\Omega(T^{0.8486}/\sqrt{\log T})$ showing why the prior mixture weight $W_{\mathrm{prior}} \sim \mathrm{Beta}(\alpha, B_t)$ cannot be replaced by $\mathrm{Beta}(\alpha, N_a)$ at fixed reservoir capacity. We also recover NPTS as the exact $\alpha = 1, K_{\mathrm{prior}} = 1, F_{0a} = \delta_B$ full-history limit (Proposition~\ref{prop:npts_equivalence}).
    \item \emph{Empirical and runtime study (Section~\ref{sec:experiments}).} Across smooth multimodal, skewed $[0,5]$ jackpot, and 5-armed sparse-prior logistic bandits, Approximated DPPS ($B_{\mathrm{batch}} = 32, K_{\mathrm{prior}} = 10$) eliminates arm starvation while maintaining constant $\approx 32.6\;\mu\mathrm{s}$ per-arm latency up to $N = 10^4$ ($10.2\times$ faster than full-history DPPS and $8.0\times$ faster than NPTS).
\end{enumerate}

\section{PROBLEM SETUP}
\label{sec:formulation}

We consider a stochastic bandit with $K$ arms $\mathcal{A} = \{1, \dots, K\}$. Each arm $a \in \mathcal{A}$ is associated with an unknown reward distribution $P^\star_a$ on $\mathcal{R} \subseteq \mathbb{R}$ having finite mean $\mu_a = \mathbb{E}_{r \sim P^\star_a}[r]$. For clarity, we assume a unique optimal arm $a^\star = \arg\max_{a \in \mathcal{A}} \mu_a$ with mean $\mu^\star = \mu_{a^\star}$, and denote the suboptimality gaps by $\Delta_a = \mu^\star - \mu_a > 0$ for $a \ne a^\star$, with $\Delta_{\min} = \min_{a \ne a^\star} \Delta_a > 0$.

At each round $t \in \{1, \dots, T\}$, the learner chooses an arm $A_t \in \mathcal{A}$ and observes $r_t \sim P^\star_{A_t}$ independently of past outcomes given $A_t$. Let $N_a(t) = \sum_{\tau=1}^t \mathbb{I}\{A_\tau = a\}$ be the pull count of arm $a$ through round $t$, $\mathcal{H}_{a,t} = \{r_{a,1}, \dots, r_{a,N_a(t)}\}$ its observed rewards, and $\mathcal{F}_t = \sigma(A_1, r_1, \dots, A_t, r_t)$ the natural filtration. When the learner maintains a random reservoir $\mathcal{D}_a(t)$ updated via independent coin flips, we write $\mathcal{G}_t = \sigma(\mathcal{F}_t, \{\mathcal{D}_a(t)\}_{a=1}^K)$ for the augmented filtration. Frequentist cumulative regret at horizon $T$ is
\begin{equation}
    R(T) = \mathbb{E}\!\left[\sum_{t=1}^T (\mu^\star - \mu_{A_t})\right] = \sum_{a:\Delta_a > 0} \Delta_a\,\mathbb{E}[N_a(T)].
    \label{eq:frequentist_regret}
\end{equation}

An index-sampling policy draws $\tilde{\mu}_a(t)$ conditionally independently across arms given $\mathcal{G}_{t-1}$ and selects
\begin{equation}
    A_t = \arg\max_{a \in \mathcal{A}} \tilde{\mu}_a(t),
    \label{eq:ts_rule}
\end{equation}
with deterministic tie-breaking (favoring $a^\star$ without loss of generality). Classical frequentist analyses of Thompson Sampling \citep{agrawal2012analysis, agrawal2013further, lattimore2020bandit} rely on pairing two properties of the sampling distribution:

\begin{definition}[Suboptimal Arm Concentration]
\label{def:concentration}
A sampling rule concentrates at horizon-independent rate if for every $a \ne a^\star$, $N_a(t-1) = n \ge 1$, and $\epsilon > 0$,
\begin{equation}
    \mathbb{P}\!\left(\tilde{\mu}_a(t) \ge \mu_a + \epsilon \;\middle|\; \mathcal{G}_{t-1}\right) \le C_1 \exp(-c_1 n \epsilon^2)
    \label{eq:concentration}
\end{equation}
on high-probability reward histories, for constants $C_1, c_1 > 0$ independent of $T$.
\end{definition}

\begin{definition}[Anti-Concentration / Stochastic Optimism]
\label{def:anti_concentration}
A sampling rule satisfies uniform anti-concentration if there exists $p_0 > 0$ independent of $t$ and $N_{a^\star}(t-1)$ such that
\begin{equation}
    \mathbb{P}\!\left(\tilde{\mu}_{a^\star}(t) \ge \mu^\star \;\middle|\; \mathcal{G}_{t-1}\right) \ge p_0 > 0 \quad \text{almost surely}.
    \label{eq:anti_concentration}
\end{equation}
\end{definition}

\section{WHY LAPLACE APPROXIMATIONS STALL}
\label{sec:laplace_failure}

To motivate moving from parameter space to distribution space, we examine how Laplace-TS violates Definition~\ref{def:anti_concentration}. Suppose rewards are modeled by a parametric family $p(r \mid \theta_a)$ with mean function $g(\theta_a) = \mathbb{E}[r \mid \theta_a]$ and Gaussian prior $\theta_a \sim \mathcal{N}(\mu_0, \sigma_0^2)$. After $n = N_a(t-1) \ge 1$ observations, Laplace-TS (Algorithm~\ref{alg:laplace_ts}, Appendix~\ref{app:proof_thm1}) computes a local mode $\hat{\theta}_{a,n}$ of the log-posterior $\mathcal{L}_{a,n}(\theta) = \sum_{k=1}^n \log p(r_{a,k} \mid \theta) - \frac{(\theta-\mu_0)^2}{2\sigma_0^2}$, evaluates the negative Hessian $H_{a,n} = -\mathcal{L}_{a,n}''(\hat{\theta}_{a,n})$, draws $\tilde{\theta}_a(t) \sim \mathcal{N}(\hat{\theta}_{a,n}, H_{a,n}^{-1})$, and forms the index $\tilde{\mu}_a(t) = g(\tilde{\theta}_a(t))$. For a logistic Bernoulli model ($g(\theta) = \sigma(\theta) = (1+e^{-\theta})^{-1}$ and $s_a = \sum_{k=1}^n r_{a,k}$), the stationarity condition $n\sigma(\hat{\theta}_{a,n}) + (\hat{\theta}_{a,n} - \mu_0)/\sigma_0^2 = s_a$ yields
\begin{equation}
    \sigma_{\mathrm{Lap},a}^2(n) = \frac{1}{n\,\sigma(\hat{\theta}_{a,n})\big(1 - \sigma(\hat{\theta}_{a,n})\big) + \sigma_0^{-2}}.
    \label{eq:laplace_var}
\end{equation}

\subsection{Mode Trapping vs.\ Finite-Horizon Logistic Stalling}

Empirical reports of Laplace-TS arm freezing \citep{chapelle2011empirical, phan2019thompson} arise from two distinct mechanisms that are worth separating carefully. On a non-concave log-posterior, a local MAP optimizer can remain permanently trapped in a suboptimal basin as $n$ grows, producing genuine asymptotic $\Omega(T)$ expected regret. On a strictly concave log-posterior such as the scalar logistic model, the global mode is unique and consistent as $n \to \infty$, so asymptotic regret is eventually logarithmic; nevertheless, an early pessimistic estimate locks the variance at $\mathcal{O}(1/m_0)$ around a low mode, making the expected geometric waiting time to retry the optimal arm grow exponentially in $m_0$. Following \citet[Theorem~1]{phan2019thompson}, we take Arm~2 to be deterministic with known reward $\mu_2^\star$, which isolates Arm~1's wake-up distribution cleanly without approximating a random Arm-2 sample by its mean.

\begin{theorem}[Unconditional Linear Regret and Finite-Horizon Stalling of Laplace-TS]
\label{thm:laplace_failure}
Consider a two-armed bandit with deterministic suboptimal Arm~2 of constant reward $\mu_2^\star$ and stochastic Arm~1 ($\mu_1^\star > \mu_2^\star$, $\Delta = \mu_1^\star - \mu_2^\star > 0$), played by Laplace-TS (Algorithm~\ref{alg:laplace_ts}).
\begin{enumerate}\itemsep=1pt\parsep=0pt
    \item[(a)] \emph{Unconditional linear regret on a smooth non-concave likelihood.}
    Let Arm~1 follow the well-specified, identifiable Gaussian model $r_{1,k} = g(\theta_1^\star) + \varepsilon_k$ with $\varepsilon_k \stackrel{\mathrm{iid}}{\sim} \mathcal{N}(0, \sigma^2)$, $\sigma = 0.1$, prior $\theta_1 \sim \mathcal{N}(0, \sigma_0^2)$ with $\sigma_0^2 = 4$, and mean map
    \begin{equation}
        g(\theta) = 0.4\,e^{-\theta^2/2} + e^{-(\theta-4)^2/2},
    \end{equation}
    where $\theta_1^\star = \arg\max_{\theta \in \mathbb{R}} g(\theta) \approx 3.9995$ ($\mu_1^\star \approx 1.0001$) and $\mu_2^\star = 0.70$ ($\Delta \approx 0.3001$). Suppose Laplace-TS tracks the local MAP mode initialized at $\theta^{(0)} = 0$ and warm-started at $\hat{\theta}_{1,n-1}$. There exists a reward-tape event $\mathcal{E}_{\mathrm{trap}}$ (independent of $T$ and all TS Gaussian draws) with $\mathbb{P}(\mathcal{E}_{\mathrm{trap}}) \ge 0.8434$ on which, for every $n \ge 1$ simultaneously, $\hat{\theta}_{1,n} \in (0, 0.02) \subset [-0.3, 0.3]$, $H_{1,n} \ge c_H n$ with $c_H = 10$, and
    \begin{equation}
        \begin{split}
        p(n) &\triangleq \mathbb{P}\!\left(g(\tilde{\theta}_1(t)) \ge \mu_2^\star \;\middle|\; N_1(t-1) = n,\, \mathcal{E}_{\mathrm{trap}}\right) \\
        &\le \tfrac{1}{2}e^{-c_1 n}, \qquad c_1 = 39.2.
        \end{split}
    \end{equation}
    With $K_T = \lceil \frac{2}{c_1}\log T \rceil$, we have $\mathbb{P}(N_1(T) > K_T \mid \mathcal{E}_{\mathrm{trap}}) \le \frac{1}{2T}$, and hence for every $T \ge 4$,
    \begin{equation}
        \begin{split}
        \mathbb{E}[R(T)] &\ge \mathbb{P}(\mathcal{E}_{\mathrm{trap}})\!\left(1 - \frac{1}{2T}\right)\!\Delta(T - K_T) \\
        &= \Omega(\Delta T).
        \end{split}
    \end{equation}
    \item[(b)] \emph{Finite-horizon stalling on the strictly concave logistic bandit.}
    Let Arm~1 follow $\mathrm{Bernoulli}(\sigma(\theta_1^\star))$ with $\mu_1^\star = 0.85$, Arm~2 yield $\mu_2^\star = 0.50$ ($\theta_2^\star = 0, \Delta = 0.35$), and $\theta_1 \sim \mathcal{N}(\mu_0, \sigma_0^2)$ with $\sigma_0^2 \le 1$. Fix any horizon-independent integer $m_0 \ge \max\!\big(7,\, \lceil 10\sigma_0^{-2}(\log 9 + \mu_0)\rceil,\, \lceil \frac{4}{3}\sigma_0^{-2}(-\mu_0 - \log 3)\rceil\big)$ and set
    \begin{equation}
        \begin{split}
        \mathcal{E}_{\mathrm{under}}(m_0) \triangleq \Bigg\{ &\frac{m_0}{10} - \frac{\log 9 + \mu_0}{\sigma_0^2} \le \sum_{k=1}^{m_0} R_{1,k} \\
        &\le \frac{m_0}{4} - \frac{\log 3 + \mu_0}{\sigma_0^2} \Bigg\},
        \end{split}
    \end{equation}
    which has constant probability $p_0(m_0) = \mathbb{P}(\mathcal{E}_{\mathrm{under}}(m_0)) > 0$ independent of $T$. On $\mathcal{E}_{\mathrm{under}}(m_0)$ at $N_1(t-1) = m_0$, we have $\hat{\theta}_{1,m_0} \in [-\log 9, -\log 3]$, $\sigma_{\mathrm{Lap},1}^2(m_0) \le (0.09 m_0 + \sigma_0^{-2})^{-1}$, and wake-up probability $p(m_0) \le \exp(-c_1^{\mathrm{log}} m_0)$ with $c_1^{\mathrm{log}} = 0.045(\log 3)^2 \approx 0.0543$. While Arm~1 remains unpulled, the waiting time to its next pull is $\mathrm{Geometric}(p(m_0))$ with mean at least $\exp(c_1^{\mathrm{log}} m_0)$, so for every horizon $m_0 < T \le \frac{1}{2}\exp(c_1^{\mathrm{log}} m_0)$,
    \begin{equation}
        \mathbb{E}[R(T)] \ge \frac{1}{2}\,p_0(m_0)\,\Delta\,(T - m_0).
    \end{equation}
\end{enumerate}
\end{theorem}

The proof (Appendix~\ref{app:proof_thm1}) couples Arm~1 to an i.i.d.\ reward tape $(R_{1,k})_{k\ge 1}$ independent of the Gaussian sampling draws $(Z_t)_{t=1}^T$. In Part~(a), the minor bump of $g$ at $\theta = 0$ has $g(0) \approx 0.40 < \mu_2^\star$, yet because $\bar{R}_n \approx 1.0 > g(\theta)$ and $g''(\theta) < 0$ on $[-0.3, 0.3]$, the squared-error residual $(\bar{R}_n - g(\theta))(-g''(\theta))$ creates a strict local maximum of $\mathcal{L}_n$ in $(0, 0.02)$ whose curvature grows linearly as $H_{1,n} \ge 10 n$. Escaping across $\{g(\theta) \ge 0.70\} \subseteq \{\theta > 3.1\}$ then requires a $2.8\sqrt{10 n}$-sigma Gaussian tail event. By contrast, exact Bayes-TS evaluates the global posterior integral, where the $\theta \approx 4$ mode dominates $\theta \approx 0$ by a factor $e^{18n}$.

\begin{remark}[Gaussian Variational Inference]
\label{rem:vi_pathology}
Fitting $q(\theta) = \mathcal{N}(\mu_{\mathrm{VI}}, \sigma_{\mathrm{VI}}^2)$ via reverse KL minimization $\min_q \KL(q \parallel p)$ exhibits the same local trapping. By Stein's lemma (Appendix~\ref{app:proof_thm1}), any 1D variational stationary point satisfies $\sigma_{\mathrm{VI}}^2 = 1 / \mathbb{E}_q[-\mathcal{L}_n''(\theta)]$. When $q$ concentrates in the local basin $[-0.3, 0.3]$ of Theorem~\ref{thm:laplace_failure}(a) or around a pessimistic logistic mode, $\sigma_{\mathrm{VI}}^2$ shrinks at rate $\mathcal{O}(1/n)$ and sub-Gaussian tail decay $\exp(-z^2/2)$ yields the same exponential waiting times.
\end{remark}

\begin{remark}[Limits of Variance Inflation and Tempering]
\label{rem:posterior_inflation}
A common remedy in parametric TS is variance inflation or fractional tempering, $\tilde{\theta}_a \sim \mathcal{N}(\hat{\theta}_a, \gamma_t^2 \sigma_{\mathrm{Lap},a}^2)$ with $\gamma_t > 1$ \citep{agrawal2013thompson, abeille2017linear, hamidi2020frequentist, jaiswal2026posterior, perneczky2026variance}. Any fixed scale $\gamma = \mathcal{O}(1)$ simply replaces $c_1$ by $c_1/\gamma^2$ and $K_T$ by $\lceil \frac{2\gamma^2}{c_1}\log T\rceil$ in Theorem~\ref{thm:laplace_failure}(a), leaving unconditional $\Omega(\Delta T)$ regret unchanged. Conversely, choosing $\gamma_t$ to grow with time breaks horizon-independent suboptimal concentration (Definition~\ref{def:concentration}): scalar inflation $\gamma_t = \Theta(\sqrt{\log t})$ inflates regret across $K-1$ arms to $\mathcal{O}\big(K(\log T)^2/\Delta\big)$, while $\gamma_t = \Omega(\sqrt{K\log t})$ yields $\mathcal{O}\big(K^2(\log T)^2/\Delta\big)$.
\end{remark}

\section{CONSTANT-TIME APPROXIMATED DPPS}
\label{sec:dpps}

To avoid parametric mode trapping without assuming a conjugate likelihood, Dirichlet Process Posterior Sampling (DPPS) \citep{vashishtha2025leveraging, vashishtha2026tmlr, vashishtha2026thesis} models each arm's reward law $P_a$ directly under a Dirichlet Process prior \citep{ferguson1973bayesian, ghosal2010dirichlet}:
\begin{equation}
    P_a \sim \DP(\alpha, F_{0a}),
\end{equation}
with concentration $\alpha > 0$ and base probability measure $F_{0a}$ on $\mathcal{R}$. Given $N_a = N_a(t-1)$ rewards $\mathcal{H}_{a,t-1}$, conjugacy gives $P_a \mid \mathcal{H}_{a,t-1} \sim \DP(\alpha + N_a, \overline{F}_{a,t})$ where $\overline{F}_{a,t} = \frac{1}{\alpha + N_a}\big(\alpha F_{0a} + \sum_{i=1}^{N_a} \delta_{r_{a,i}}\big)$. Evaluating the mean functional $\int r\,dP_a(r)$ via Sethuraman's stick-breaking representation \citep{sethuraman1994constructive} requires an infinite prior series together with $N_a$ empirical weights, costing $\mathcal{O}(N_a) = \mathcal{O}(t)$ operations at step $t$.

\subsection{Reservoir Subsampling and Stick-Breaking Truncation}

Approximated DPPS reduces per-step computation to $\mathcal{O}(1)$ and memory to $\mathcal{O}(K B_{\mathrm{batch}})$ via two modifications (full pseudocode in Algorithm~\ref{alg:approximated_dpps}, Appendix~\ref{app:algorithm_dpps}).

First, for each arm $a$, we maintain the exact pull count $N_a$, exact reward sum $S_a$, and a fixed-capacity array $\mathcal{D}_a(t-1) \in \mathbb{R}^{B_{\mathrm{batch}}}$ updated in $\mathcal{O}(1)$ time by Vitter's Algorithm~R \citep{vitter1985random}: the $N_a$-th observation is inserted directly while $N_a \le B_{\mathrm{batch}}$, and otherwise overwrites a uniformly chosen slot $J \in \{1, \dots, B_{\mathrm{batch}}\}$ with probability $B_{\mathrm{batch}}/N_a$. At round $t$, the active reservoir size is $B_t \triangleq \min(B_{\mathrm{batch}}, N_a(t-1))$, and $\mathcal{D}_a(t-1)$ forms an exact uniform without-replacement sample of size $B_t$ from $\mathcal{H}_{a,t-1}$.

Second, for any truncation depth $K_{\mathrm{prior}} \ge 1$, we draw prior atoms $\phi_{a,1}, \dots, \phi_{a,K_{\mathrm{prior}}} \stackrel{\mathrm{iid}}{\sim} F_{0a}$ and truncated $\mathrm{GEM}(\alpha)$ sticks $V_j' \stackrel{\mathrm{iid}}{\sim} \mathrm{Beta}(1, \alpha)$ for $j = 1, \dots, K_{\mathrm{prior}}-1$ with terminal stick $V_{K_{\mathrm{prior}}}' = 1$, setting $\bar{w}_{\mathrm{prior},j} = V_j' \prod_{l < j}(1 - V_l')$ and $\tilde{\mu}_{a,\mathrm{prior}}(t) = \sum_{j=1}^{K_{\mathrm{prior}}} \bar{w}_{\mathrm{prior},j} \phi_{a,j}$.

Conditioned on $\mathcal{G}_{t-1}$, the subsampled conjugate DP posterior $\DP\big(\alpha + B_t, \overline{F}_{a,t}^{(B_t)}\big)$ with $\overline{F}_{a,t}^{(B_t)} = \frac{1}{\alpha + B_t}\big(\alpha F_{0a} + \sum_{i=1}^{B_t}\delta_{\mathcal{D}_{a,i}(t-1)}\big)$ splits into an independent prior mass $W_{\mathrm{prior}} \sim \mathrm{Beta}(\alpha, B_t)$ (setting $W_{\mathrm{prior}} \equiv 1$ when $B_t = 0$) and empirical simplex weights $\bar{w}_{\mathrm{emp}} \sim \mathrm{Dirichlet}(1, \dots, 1)$ on $\Delta^{B_t-1}$:
\begin{equation}
    \tilde{\mu}_a(t) = (1 - W_{\mathrm{prior}})\,\tilde{\mu}_{a,\mathrm{emp}}(t) + W_{\mathrm{prior}}\,\tilde{\mu}_{a,\mathrm{prior}}(t).
    \label{eq:dpps_sampling_formula}
\end{equation}
We analyze two $\mathcal{O}(B_{\mathrm{batch}})$ choices for the empirical draw $\tilde{\mu}_{a,\mathrm{emp}}(t)$, corresponding to raw reservoir reweighting and control-variate centering around the exact running mean $\bar{Y}_a = S_a / N_a$:
\begin{align}
    \tilde{\mu}_{a,\mathrm{emp}}^{\mathrm{unc}}(t) &\triangleq \sum_{i=1}^{B_t} \bar{w}_{\mathrm{emp},i}\,\mathcal{D}_{a,i}(t-1), \label{eq:dpps_unc} \\
    \tilde{\mu}_{a,\mathrm{emp}}^{\mathrm{CV}}(t) &\triangleq \bar{Y}_a + \sqrt{\frac{B_t}{N_a}} \sum_{i=1}^{B_t} \bar{w}_{\mathrm{emp},i}\big(\mathcal{D}_{a,i}(t-1) - \bar{R}_{\mathcal{D}_a}\big), \label{eq:dpps_cv}
\end{align}
where $\bar{R}_{\mathcal{D}_a} = \frac{1}{B_t}\sum_{i=1}^{B_t}\mathcal{D}_{a,i}(t-1)$ is the reservoir mean. Notice that~\eqref{eq:dpps_unc} and~\eqref{eq:dpps_cv} coincide whenever $N_a \le B_{\mathrm{batch}}$ (and $\mathcal{D}_{a,1} - \bar{R}_{\mathcal{D}_a} = 0$ when $B_t = 1$).

\section{THEORETICAL GUARANTEES}
\label{sec:theory}

We next analyze anti-concentration, finite-time frequentist regret, control-variate variance scaling, and the exact reduction to NPTS.

\begin{assumption}[Bounded Rewards and Base-Measure Support]
\label{ass:support}
Each reward distribution $P_a^\star$ is supported on a bounded interval $[r_{\min}, r_{\max}]$---taken without loss of generality to be $[0, 1]$ after affine rescaling---with unique optimal arm $a^\star$ and gaps $\Delta_a = \mu^\star - \mu_a > 0$ ($a \ne a^\star$).
\begin{enumerate}\itemsep=0pt\parsep=0pt
    \item[(i)] \emph{Optimism coverage (Theorem~\ref{thm:dpps_anti_concentration}):} $F_{0a^\star}$ has finite mean $m_0 = \mathbb{E}_{F_{0a^\star}}[\phi]$ and variance $v_0 = \Var_{F_{0a^\star}}(\phi) < \infty$, with $p_\delta \triangleq F_{0a^\star}([\mu^\star + 2\delta, \infty)) > 0$ for some $\delta > 0$.
    \item[(ii)] \emph{Bounded prior and upper-endpoint support (Theorem~\ref{thm:dpps_regret}):} $\mathrm{supp}(F_{0a}) \subseteq [0, 1]$ for all $a \in \mathcal{A}$, and $F_{0a^\star}([1-\epsilon, 1]) > 0$ for every $\epsilon > 0$.
\end{enumerate}
\end{assumption}

\begin{remark}[Why Upper-Endpoint Support Matters]
\label{rem:upper_endpoint_necessity}
While Condition~(i) suffices for fixed-batch anti-concentration, Condition~(ii) cannot be relaxed to interior support above $\mu^\star$ when $B_{\mathrm{batch}}$ scales with $T$. For instance, if $P_{a^\star}^\star = \mathrm{Bernoulli}(0.50)$, $\mu_2 = 0.45$, and $F_{0a^\star} = \delta_{0.60}$ (satisfying Condition~(i) with $\delta = 0.05$ but missing the upper endpoint $1$), then after $s$ consecutive zeros (probability $0.5^s$), exceeding $\tau_2 = 0.4875$ requires $0.60 W_{\mathrm{prior}} \ge 0.4875$. At $\alpha = 1$, this occurs with probability $p_s^\star = (0.1875)^s$, so $\mathbb{E}[1/p_s^\star] \ge (0.5/0.1875)^s = (8/3)^s$ diverges exponentially even for full-history DPPS.
\end{remark}

\subsection{\texorpdfstring{$K_{\mathrm{prior}}$}{K\_prior}-Independent Anti-Concentration}

A naive union bound over $K_{\mathrm{prior}}$ unbounded prior atoms degrades exponentially as $q^{K_{\mathrm{prior}}-1}$, which would collapse if $K_{\mathrm{prior}}$ grew with $T$. Observing instead that the residual stick-breaking weights after $V_1'$ normalize to a convex combination with $\ell_2$-norm at most $1$ lets us control the tail via Cantelli's inequality independently of $K_{\mathrm{prior}}$.

\begin{theorem}[\texorpdfstring{$K_{\mathrm{prior}}$}{K\_prior}-Independent Anti-Concentration]
\label{thm:dpps_anti_concentration}
Under Assumption~\ref{ass:support}(i), for any $\alpha > 0$, $B_{\mathrm{batch}} \ge 1$, $K_{\mathrm{prior}} \ge 1$, $B_t = \min(B_{\mathrm{batch}}, N_{a^\star}(t-1))$, and $\mathcal{G}_{t-1}$, Approximated DPPS in uncentered mode~\eqref{eq:dpps_unc} ($L = 0$) and control-variate mode~\eqref{eq:dpps_cv} ($L = 1$) satisfies
\begin{equation}
    \mathbb{P}\!\left(\tilde{\mu}_{a^\star}(t) \ge \mu^\star \;\middle|\; \mathcal{G}_{t-1}\right) \ge p_{\min}(B_{\mathrm{batch}}) > 0 \;\; \text{a.s.},
\end{equation}
where $M_0 \triangleq \max(0, \sqrt{v_0} - m_0)$ ($M_0 = 0, c_{\mathrm{tail}} = 1$ when $\mathrm{supp}(F_{0a^\star}) \subseteq [0,\infty)$, and $c_{\mathrm{tail}} = \frac{1}{2}$ otherwise), $\eta \triangleq \min\!\big(1, \frac{\delta}{2(M_0 + \mu^\star + 2\delta)}\big)$, $\gamma \triangleq \frac{\mu^\star + L}{\mu^\star + 3\delta/2 + L} \in (0,1)$, and
\begin{equation}
    p_{\min}(B_{\mathrm{batch}}) \triangleq c_{\mathrm{tail}}\,p_\delta\,\eta^\alpha\,\mathbb{P}\!\left(\mathrm{Beta}(\alpha, B_{\mathrm{batch}}) \ge \gamma\right) > 0
\end{equation}
is independent of $K_{\mathrm{prior}}$, $N_{a^\star}(t-1)$, and $t$.
\end{theorem}

The key mechanism (proved in Appendix~\ref{app:proof_thm2}) is that capping the active sample size at $B_t \le B_{\mathrm{batch}}$ prevents the prior mass $W_{\mathrm{prior}} \sim \mathrm{Beta}(\alpha, B_t)$ from collapsing below $\mathrm{Beta}(\alpha, B_{\mathrm{batch}})$ during early under-sampled phases, in sharp contrast to the $\mathcal{O}(1/n)$ inverse-Hessian collapse of Laplace-TS.

\subsection{Frequentist Regret and Control-Variate Scaling}

Combining Theorem~\ref{thm:dpps_anti_concentration} with without-replacement concentration \citep{serfling1974probability} and an $M$-bin tilted Dirichlet empirical-likelihood bound yields a finite-time frequentist guarantee valid for all $K_{\mathrm{prior}} \ge 1$.

\begin{theorem}[Frequentist Regret of Uncentered Approximated DPPS]
\label{thm:dpps_regret}
Under Assumption~\ref{ass:support}(i)--(ii), for any $\alpha > 0$, $K_{\mathrm{prior}} \ge 1$, $B_{\mathrm{batch}} \ge 1$, and $T \ge 2$, Uncentered Approximated DPPS~\eqref{eq:dpps_unc} satisfies
\begin{equation}
    \label{eq:finite_batch_regret_bound}
    \begin{split}
    R(T) &\le \sum_{a:\Delta_a > 0}\bigg[\frac{80\log T}{\Delta_a} \\
    &\quad + C_{2,a}\,T\,\Delta_a \exp\!\left(-c\,B_{\mathrm{batch}}\Delta_a^2\right)\bigg] + C_3,
    \end{split}
\end{equation}
where $c = \frac{1}{180}$ and $C_{2,a}, C_3 > 0$ are finite problem-dependent constants (depending on $\alpha, \mu^\star, \Delta_a, F_{0a^\star}$; Appendix~\ref{app:proof_thm3}) independent of $T$, $K_{\mathrm{prior}}$, and $B_{\mathrm{batch}}$.
\end{theorem}

In~\eqref{eq:finite_batch_regret_bound}, the second term reflects the $\mathcal{O}(1/\sqrt{B_{\mathrm{batch}}})$ subsampling fluctuation of the uncentered reservoir mean $\bar{R}_{\mathcal{D}_a}$ around $\bar{Y}_a$ once $N_a > B_{\mathrm{batch}}$. Centering the Dirichlet draw at the exact running mean $\bar{Y}_a$ via~\eqref{eq:dpps_cv} removes this empirical mean offset while exposing a subtle interaction with the prior weight schedule.

\begin{proposition}[Control-Variate Reservoir Properties and Prior-Weight Trade-Off]
\label{prop:cv_dpps}
Consider Control-Variate Reservoir DPPS~\eqref{eq:dpps_cv} with persistent Vitter reservoir $\mathcal{D}_a(t-1)$ and $W_{\mathrm{prior}} \sim \mathrm{Beta}(\alpha, B_t)$ under Assumption~\ref{ass:support}(i)--(ii). For every $a \in \mathcal{A}$ with $N_a \ge 1$:
\begin{enumerate}\itemsep=1pt\parsep=0pt
    \item[(a)] \emph{Unbiasedness and variance matching.} $\mathbb{E}[\tilde{\mu}_{a,\mathrm{emp}}^{\mathrm{CV}}(t) \mid \mathcal{G}_{t-1}] = \bar{Y}_a$, and for $B_t \ge 2$, $\Var(\tilde{\mu}_{a,\mathrm{emp}}^{\mathrm{CV}}(t) \mid \mathcal{G}_{t-1}) = \frac{B_t - 1}{N_a(B_t + 1)} s_{\mathcal{D}_a}^2$, whose expectation given $\mathcal{H}_{a,t-1}$ equals $\frac{B_t - 1}{N_a(B_t + 1)} s_{a,N_a}^2$---within factor $\frac{B_t-1}{B_t+1}$ ($\frac{31}{33} \approx 93.9\%$ at $B_t = 32$) of the full-history Dirichlet variance $\frac{N_a-1}{N_a(N_a+1)} s_{a,N_a}^2$.
    \item[(b)] \emph{Sharper suboptimal concentration.} Setting $\ell_a^{\mathrm{CV}} = \lceil \frac{360\log T}{\Delta_a^2}\rceil$, suboptimal over-estimation satisfies
    \begin{equation}
        \begin{split}
        &\sum_{t=1}^T \mathbb{P}\!\left(A_t = a,\, \tilde{\mu}_a(t) > \mu_a + \tfrac{\Delta_a}{2},\, N_a(t\!-\!1) \ge \ell_a^{\mathrm{CV}}\right) \\
        &\!\le \mathcal{O}\!\left(\frac{1}{\Delta_a^2}\right) \!+\! \frac{2^\alpha}{T} \!+\! 2^\alpha T \exp\!\left(-\frac{B_{\mathrm{batch}}\Delta_a}{18}\right)\!,
        \end{split}
    \end{equation}
    removing empirical subsampling error for every $B_{\mathrm{batch}} \ge 1$ and improving the residual prior-weight exponent from $B_{\mathrm{batch}}\Delta_a^2$ to $B_{\mathrm{batch}}\Delta_a$.
    \item[(c)] \emph{Why $W_{\mathrm{prior}}$ cannot decay as $\mathrm{Beta}(1, N_a)$ at fixed $B_{\mathrm{batch}}$.} Because $W_{\mathrm{prior}} \sim \mathrm{Beta}(\alpha, B_t)$ retains mean $\frac{\alpha}{\alpha + B_{\mathrm{batch}}}$ for $N_a > B_{\mathrm{batch}}$, driving the residual prior tail below $1/T$ still requires $B_{\mathrm{batch}} = \Omega(\log T/\Delta_{\min})$ (and bounding the optimal-arm coupling sum for a persistent CV reservoir remains open; Appendix~\ref{app:proof_cv}). However, naively replacing $W_{\mathrm{prior}}$ by $\mathrm{Beta}(1, N_a)$ at fixed $B_{\mathrm{batch}} \ge 1$ in~\eqref{eq:dpps_cv} causes polynomial regret $\mathbb{E}[R(T)] = \Omega\big(T^{0.8486}/\sqrt{\log T}\big)$ on a two-armed Bernoulli instance ($\mu_1^\star = 0.85$, deterministic $\mu_2 = 0.80$, $F_{01} = \delta_1$), because the bounded CV fluctuation $|\tilde{\mu}_{1,\mathrm{emp}}^{\mathrm{CV}} - \bar{Y}_1| \le \sqrt{B_{\mathrm{batch}}/N_1}$ vanishes deterministically once $N_1 \gg B_{\mathrm{batch}}/\Delta^2$.
\end{enumerate}
\end{proposition}

\begin{corollary}[Logarithmic Regret Recovery and Unbounded Gaussian Priors]
\label{cor:batch_logarithmic}
Under Assumption~\ref{ass:support}(i)--(ii), choosing
\begin{equation}
    B_{\mathrm{batch}} \ge \frac{180}{\Delta_{\min}^2}\log\!\left(\frac{\max_{a\ne a^\star} C_{2,a}\,T}{\Delta_{\min}}\right) = \Omega\!\left(\frac{\log T}{\Delta_{\min}^2}\right)
\end{equation}
in Theorem~\ref{thm:dpps_regret} yields optimal problem-dependent logarithmic regret:
\begin{equation}
    R(T) \le \sum_{a:\Delta_a > 0} \frac{80\log T}{\Delta_a} + \mathcal{O}(1).
\end{equation}
When rewards have unknown scale and one chooses an unbounded Gaussian base measure $F_{0a} = \mathcal{N}(m_0, v_0)$ (as in Experiment~2), saddle-point integration of the product tail $\mathbb{P}(\mathrm{Beta}(1,n)\cdot\mathcal{N}(0,v_0) \ge \epsilon) \asymp \exp\!\big(-\frac{3}{2}(n\epsilon/\sqrt{v_0})^{2/3}\big)$ increases the suboptimal burn-in by an additive $\mathcal{O}\big(K\sqrt{v_0}(\log T)^{3/2}\big)$ term without requiring a known support bound (Appendix~\ref{app:proof_cor1}).
\end{corollary}

\subsection{Exact Reduction to NPTS}
\label{sec:npts_unification}

Finally, full-history DPPS contains NPTS \citep{riou2020bandit} as an exact boundary special case.

\begin{proposition}[Algebraic Equivalence to NPTS]
\label{prop:npts_equivalence}
For $\alpha = 1$, $K_{\mathrm{prior}} = 1$, $F_{0a} = \delta_B$, and full history $B_t = N_a(t-1)$, Approximated DPPS~\eqref{eq:dpps_sampling_formula}--\eqref{eq:dpps_unc} coincides in distribution with NPTS for every $N_a \ge 0$: $\tilde{\mu}_a = B$ at $N_a = 0$, and for $N_a \ge 1$,
\begin{equation}
    \begin{aligned}
    \tilde{\mu}_{a,\mathrm{NPTS}} &= \sum_{i=1}^{N_a} w_i r_{a,i} + w_{N_a+1} B, \\
    (w_1, \dots, w_{N_a+1}) &\sim \Dir(1, \dots, 1).
    \end{aligned}
\end{equation}
\end{proposition}

\begin{proof}
When $N_a = 0$, $B_t = 0$ sets $W_{\mathrm{prior}} = 1$ and $\phi_{a,1} = B$ a.s., so $\tilde{\mu}_a = B$. For $N_a \ge 1$, draw $G_1, \dots, G_{N_a+1} \stackrel{\mathrm{iid}}{\sim} \mathrm{Exp}(1)$ and set $S = \sum_{i=1}^{N_a} G_i \sim \mathrm{Gamma}(N_a, 1)$. By Lukacs's Gamma--Dirichlet independence theorem \citep{lukacs1955characterization}, $\bar{w}_{\mathrm{emp}} = (G_1/S, \dots, G_{N_a}/S) \sim \Dir(1,\dots,1)$ is independent of $S$, and therefore independent of $W_{\mathrm{prior}} = \frac{G_{N_a+1}}{S + G_{N_a+1}} \sim \mathrm{Beta}(1, N_a)$. Hence $\big((1-W_{\mathrm{prior}})\bar{w}_{\mathrm{emp}},\, W_{\mathrm{prior}}\big) = \frac{(G_1,\dots,G_{N_a+1})}{S + G_{N_a+1}} \sim \Dir(1, \dots, 1)$.
\end{proof}

Compared with NPTS \citep{riou2020bandit} and full-history Dirichlet Sampling \citep{baudry2021optimism}, general base measures $F_{0a}$ remove reliance on a single hard upper bound $B$, allow domain-informed priors through $(\alpha, F_{0a})$, and---combined with Vitter's reservoir---replace $\mathcal{O}(t)$ simplex sampling by $\mathcal{O}(1)$ per-round updates.

\section{EMPIRICAL EVALUATION}
\label{sec:experiments}

\begin{figure*}[t]
\centering
\vspace{-0.2em}
\includegraphics[width=\textwidth]{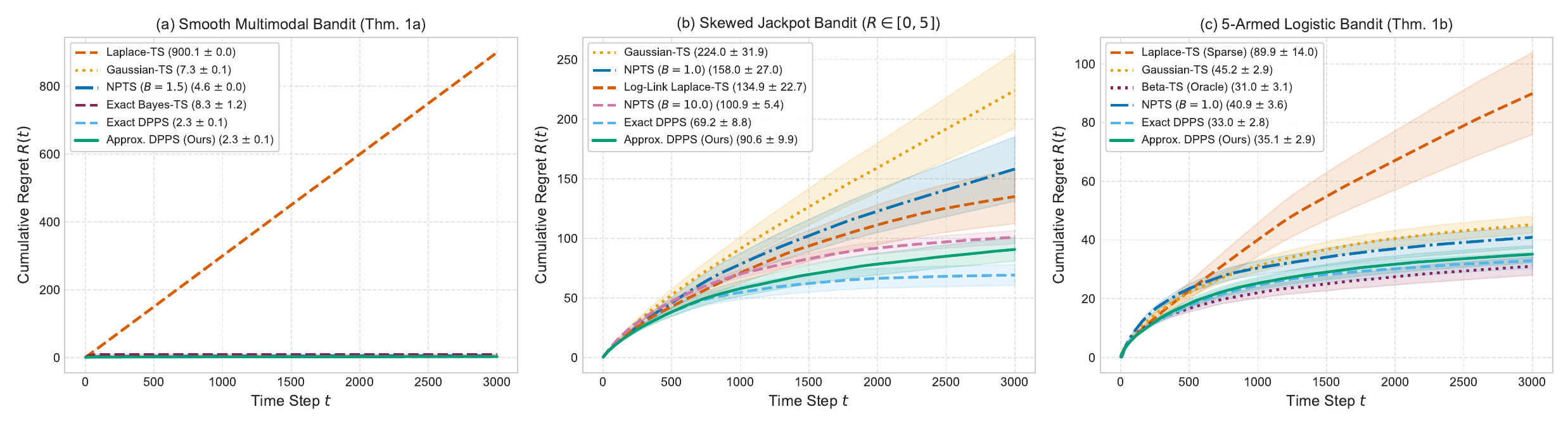}
\vspace{-0.4em}
\caption{Cumulative regret (mean $\pm$ SE over 40 seeds, $T = 3{,}000$) across three bandit environments. (a) Smooth Multimodal Continuous Bandit (Theorem~\ref{thm:laplace_failure}a): local-mode Laplace-TS stalls on all 40 seeds ($900.1 \pm 0.0$), whereas Exact Bayes-TS ($8.3 \pm 1.2$) and Approximated DPPS ($B_{\mathrm{batch}} = 32, K_{\mathrm{prior}} = 10$; $2.3 \pm 0.1$) incur $0.0\%$ starvation. (b) 3-Armed Skewed Jackpot Bandit ($R \in [0, 5]$): Gaussian-TS ($40.0\%$ starvation, $224.0 \pm 31.9$), misspecified NPTS ($B = 1.0$; $22.5\%$ starvation, $158.0 \pm 27.0$), and Log-Link Laplace-TS ($7.5\%$ starvation, $134.9 \pm 22.7$) suffer arm freezing, while conservative NPTS ($B = 10.0$; $100.9 \pm 5.4$) over-explores; Approximated DPPS with open Gaussian $F_{0a}$ reaches $90.6 \pm 9.9$ ($0.0\%$ starvation). (c) 5-Armed Sparse-Prior Logistic Bandit (Theorem~\ref{thm:laplace_failure}b): sparse-prior Laplace-TS freezes in $37.5\%$ of runs ($89.9 \pm 14.0$), whereas Approximated DPPS achieves $35.1 \pm 2.9$ ($0.0\%$ starvation), close to Full-History DPPS ($33.0 \pm 2.8$) and Conjugate Oracle Beta-TS ($31.0 \pm 3.1$).}
\label{fig:empirical_regret}
\end{figure*}

\begin{table*}[t]
\centering
\vspace{0.5em}
\caption{Cumulative regret at $T = 3{,}000$ (mean $\pm$ SE and starvation percentage across 40 seeds) on all three benchmarks, together with per-arm decision latency at history size $N = 10{,}000$. Bold entries mark the lowest mean regret (including ties at $0.1$) and the fastest parametric vs.\ constant-time nonparametric latencies.}
\label{tab:results_summary}
\vspace{0.2em}
\resizebox{\textwidth}{!}{%
\begin{tabular}{lcccc}
\toprule
\textbf{Algorithm} & \textbf{Exp.\ 1 (Multimodal)} & \textbf{Exp.\ 2 (Skewed Jackpot)} & \textbf{Exp.\ 3 (5-Arm Logistic)} & \textbf{Latency ($N=10^4$)} \\
\midrule
Laplace-TS (Local / Sparse)$^\dagger$ & $900.1 \pm 0.0$ ($100.0\%$) & $134.9 \pm 22.7$ ($7.5\%$) & $89.9 \pm 14.0$ ($37.5\%$) & $204.1\;\mu\mathrm{s}$ ($8.4\;\mu\mathrm{s}^\ddagger$) \\
Gaussian-TS & $7.3 \pm 0.1$ ($0.0\%$) & $224.0 \pm 31.9$ ($40.0\%$) & $45.2 \pm 2.9$ ($0.0\%$) & $\mathbf{3.2\;\mu\mathrm{s}}$ \\
NPTS (Default $B = 1.5 / 1.0 / 1.0$) & $4.6 \pm 0.0$ ($0.0\%$) & $158.0 \pm 27.0$ ($22.5\%$) & $40.9 \pm 3.6$ ($0.0\%$) & $260.0\;\mu\mathrm{s}$ \\
NPTS (Conservative $B = 10.0$) & --- & $100.9 \pm 5.4$ ($0.0\%$) & --- & $260.0\;\mu\mathrm{s}$ \\
Exact Oracle TS (Bayes / Beta) & $8.3 \pm 1.2$ ($0.0\%$) & --- & $\mathbf{31.0 \pm 3.1}$ ($0.0\%$) & --- \\
Exact DPPS (Full History) & $\mathbf{2.3 \pm 0.1}$ ($0.0\%$) & $\mathbf{69.2 \pm 8.8}$ ($0.0\%$) & $33.0 \pm 2.8$ ($0.0\%$) & $332.1\;\mu\mathrm{s}$ \\
\textbf{Approx.\ DPPS (Ours, CV $B=32$)} & $\mathbf{2.3 \pm 0.1}$ ($0.0\%$) & $90.6 \pm 9.9$ ($0.0\%$) & $35.1 \pm 2.9$ ($0.0\%$) & $\mathbf{32.6\;\mu\mathrm{s}}$ \\
\bottomrule
\end{tabular}%
}
\vspace{0.2em}
{\footnotesize \raggedright $^\dagger$Exp.\ 1: exact multimodal likelihood ($\mathcal{N}(0,4)$ prior); Exp.\ 2: unclipped mean-consistent log-link GLM $\mu(\theta)=e^\theta$ ($\mathcal{N}(-0.5,0.5)$ prior); Exp.\ 3: logistic likelihood ($\mathcal{N}(-1.2,0.5)$ sparse prior; neutral $\mathcal{N}(0,1)$ achieves $33.1 \pm 3.2, 0.0\%$). $^\ddagger$L-BFGS-B ($204.1\;\mu\mathrm{s}$) vs.\ 1D analytic Newton ($8.4\;\mu\mathrm{s}$).\par}
\vspace{-0.3em}
\end{table*}

We evaluate Approximated DPPS on 40 independent random seeds over horizon $T = 3{,}000$ across three environments designed to probe non-concave mode trapping (Theorem~\ref{thm:laplace_failure}a), unknown-scale heavy skewness, and finite-horizon logistic stalling (Theorem~\ref{thm:laplace_failure}b) alongside reservoir and truncation ablations. Every run uses deterministic per-seed environment and policy streams (\texttt{RandomState(42 + 101*run\_idx)} and \texttt{RandomState(10042 + 101*run\_idx)} for \texttt{run\_idx} $\in \{0, \dots, 39\}$), so identical hyperparameter settings share identical trajectories across main tables and ablation plots. Summary tables and bar labels format the 2-decimal rounded metrics from our evaluation suite, reporting $\mathrm{SE} = \hat{\sigma}_{\mathrm{pop}}/\sqrt{40}$ (\texttt{ddof=0}). A seed is counted as \emph{starved} if the optimal arm is pulled in fewer than $5\%$ of rounds during the second half of the horizon ($t \in [1{,}501, 3{,}000]$).

\subsection{Smooth Multimodal Continuous Bandit}

Experiment~1 implements the exact two-armed Gaussian regression model of Theorem~\ref{thm:laplace_failure}(a), where Arm~1 draws $r \sim \mathcal{N}(g(\theta_1^\star), 0.1^2)$ under $g(\theta) = 0.4\,e^{-\theta^2/2} + e^{-(\theta-4)^2/2}$ ($\mu_1^\star \approx 1.0001$) and Arm~2 pays a deterministic reward $\mu_2^\star = 0.70$ ($\Delta \approx 0.3001$). Parametric Laplace-TS and Exact Bayes-TS (numerical quadrature) are given the true observation likelihood and neutral prior $\theta_1 \sim \mathcal{N}(0, 4)$, whereas DPPS uses an unclipped Gaussian base measure $F_{0a} = \mathcal{N}(0.5, 0.5^2)$ ($\alpha = 1.0$) whose prior mean $0.50 < \mu_2^\star$ does not favor Arm~1.

\begin{figure*}[t]
\centering
\vspace{-0.2em}
\includegraphics[width=0.96\textwidth]{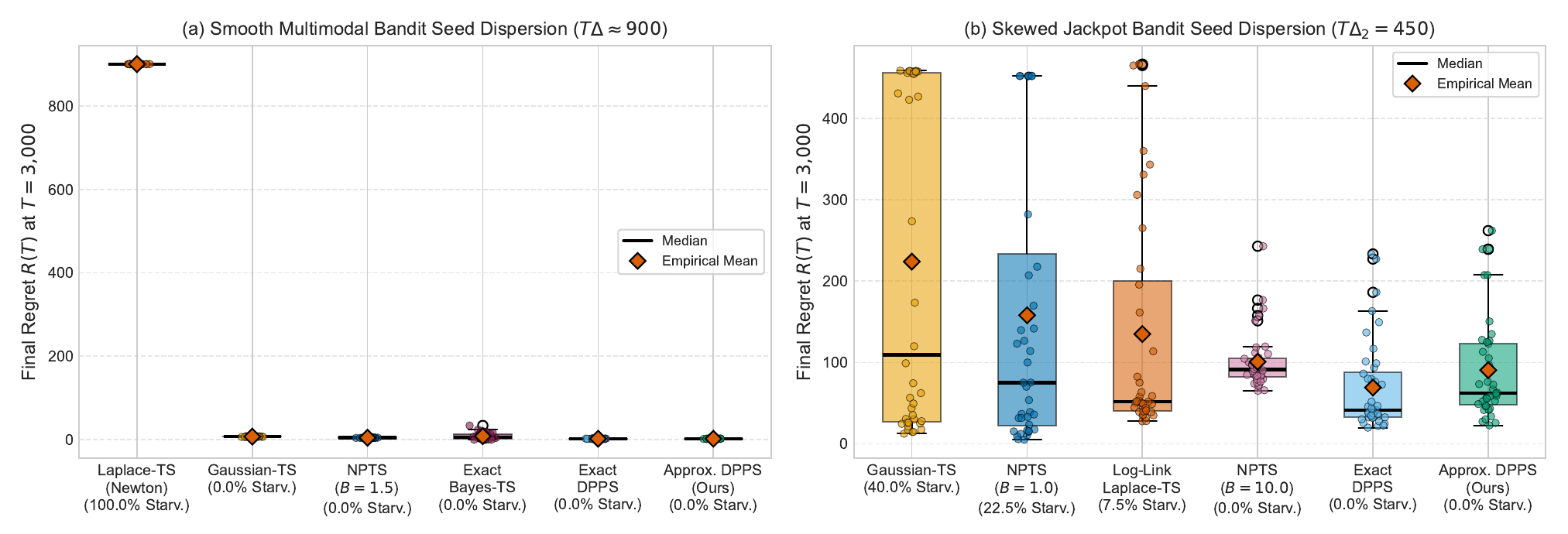}
\vspace{-0.4em}
\caption{Seed-level final regret distributions ($R(T)$ at $T = 3{,}000$ across 40 seeds, showing boxplots, medians, empirical means, and individual seed outcomes). (a) Smooth Multimodal Continuous Bandit: Laplace-TS stalls on all 40 seeds at $R(T) \approx 900.1$, whereas Exact Bayes-TS and Approximated DPPS concentrate tightly near zero regret with $0.0\%$ starvation. (b) 3-Armed Skewed Jackpot Bandit: Gaussian-TS ($40.0\%$ starvation) and misspecified NPTS ($B = 1.0$; $22.5\%$ starvation) display bimodal collapse reaching $T\Delta_2 = 450$ (and slightly higher when Arm~3 is pulled), whereas Approximated DPPS achieves $90.6 \pm 9.9$ (median $62.4$) with $0.0\%$ starvation.}
\label{fig:jackpot_regret}
\vspace{-0.3em}
\end{figure*}

Figure~\ref{fig:empirical_regret}(a), Table~\ref{tab:results_summary}, and the seed-level dispersion plot in Figure~\ref{fig:jackpot_regret}(a) confirm Theorem~\ref{thm:laplace_failure}(a) sharply. Both analytic Newton and L-BFGS-B Laplace-TS converge to the suboptimal local mode $\hat{\theta}_{1,1} \in (0, 0.02)$ after a single observation of Arm~1 and never pull Arm~1 again on any of the 40 seeds ($100.0\%$ starvation, regret $900.1 \pm 0.0 \approx (T-1)\Delta$). By contrast, Exact Bayes-TS integrates across both modes to achieve $8.3 \pm 1.2$ regret ($0.0\%$ starvation), and Approximated DPPS ($B_{\mathrm{batch}} = 32, K_{\mathrm{prior}} = 10$, CV) matches Full-History DPPS at $2.3 \pm 0.1$ ($0.0\%$ starvation).

\subsection{Skewed Heavy-Tailed Jackpot Bandit (\texorpdfstring{$R \in [0, 5]$}{R in [0, 5]})}
\label{sec:exp_npts}

Experiment~2 tests robustness when rewards exhibit rare high-value payoffs of unknown scale. Arm~1 returns $5.0$ with probability $0.15$ and $0.0$ with probability $0.85$ ($\mu_1^\star = 0.75$, $\Var(R_1) = 3.1875$), while Arms~2 and~3 return deterministic payoffs $0.60$ and $0.40$ ($\Delta_2 = 0.15$).

This environment exposes the boundary sensitivity of NPTS \citep{riou2020bandit} directly. When NPTS is configured with the standard $[0, 1]$ bound $B = 1.0 < 5.0$ and the first $N_1$ pulls of Arm~1 all return $0$ (an event of probability $0.85^{N_1}$), its index reduces to $\tilde{\mu}_{1,\mathrm{NPTS}} = w_{N_1+1}$ with $w_{N_1+1} \sim \mathrm{Beta}(1, N_1)$, which exceeds Arm~2's payoff $0.60$ with single-step probability
\begin{equation}
    \mathbb{P}(w_{N_1+1} > 0.60) = (1 - 0.60)^{N_1} = 0.40^{N_1}.
\end{equation}
After just $N_1 = 9$ early zeros (probability $0.85^9 \approx 23.2\%$), the expected geometric waiting time to retry Arm~1 reaches $0.40^{-9} \approx 3{,}815 > T = 3{,}000$, failing to wake up over the remaining $2{,}991$ rounds with probability $(1 - 0.40^9)^{2991} \approx 45.6\%$ (a joint contribution of $0.85^9 \times 0.4565 \approx 10.6\%$ from $N_1 = 9$ alone). Across all 40 seeds (Figure~\ref{fig:empirical_regret}b and Figure~\ref{fig:jackpot_regret}b), misspecified NPTS ($B = 1.0$) freezes in $22.5\%$ of runs (9/40 seeds; $158.0 \pm 27.0$, median $75.2$). Raising the support bound to $B = 10.0$ prevents starvation ($0.0\%$) but forces persistent over-exploration of Arms~2 and~3 ($100.9 \pm 5.4$, median $91.1$).

Parametric baselines struggle for complementary reasons: fixed-variance Gaussian-TS ($\sigma_{\mathrm{obs}}^2 = 0.25 \ll 3.1875$) underestimates reward dispersion and starves in $40.0\%$ of runs (16/40 seeds; $224.0 \pm 31.9$, median $109.5$), while an unclipped mean-consistent log-link GLM Laplace-TS model ($\mu(\theta) = e^\theta$, prior $\mathcal{N}(-0.5, 0.5)$) incurs $134.9 \pm 22.7$ regret with $7.5\%$ starvation (3/40 seeds). Equipped with an open Gaussian base measure $F_{0a} = \mathcal{N}(2.0, 1.5^2)$ ($\alpha = 1.0$), Approximated DPPS ($B_{\mathrm{batch}} = 32, K_{\mathrm{prior}} = 10$) achieves $0.0\%$ starvation and $90.6 \pm 9.9$ regret (median $62.4$), lowering mean regret by $42.7\%$ relative to NPTS ($B = 1.0$) and $32.9\%$ relative to Log-Link Laplace-TS.

\subsection{Logistic Bandit, Reservoir Ablations, and Per-Step Latency}

\begin{figure*}[t]
\centering
\vspace{-0.2em}
\includegraphics[width=\textwidth]{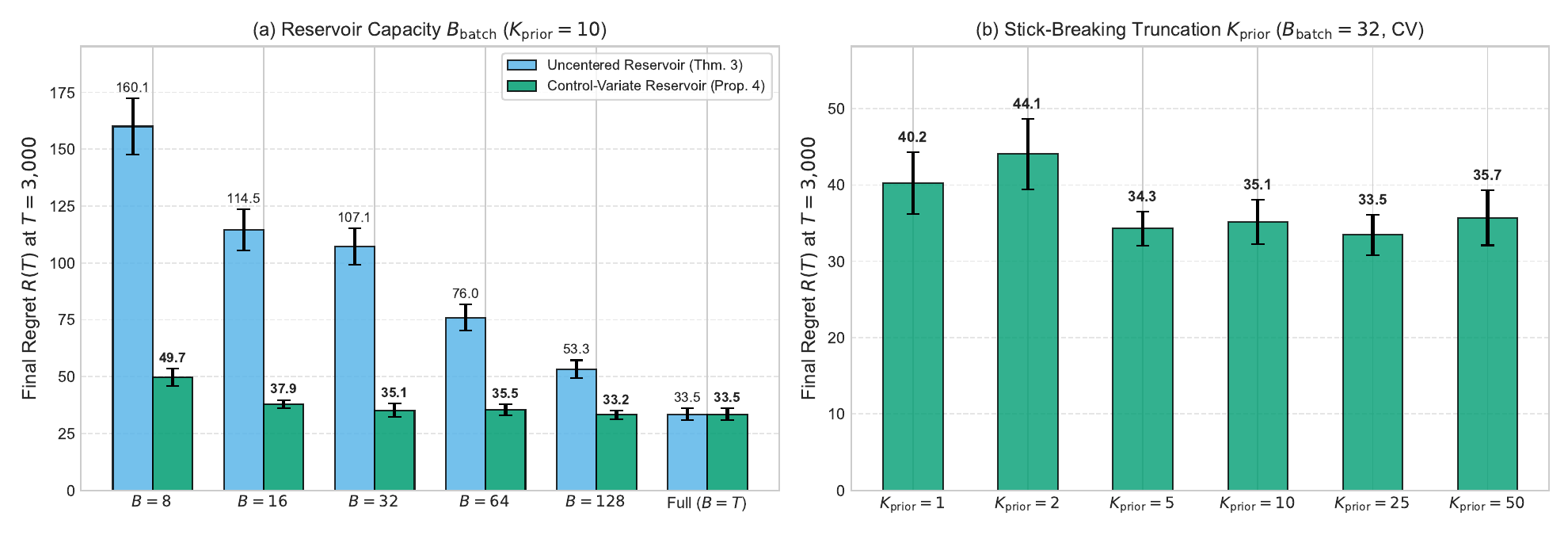}
\vspace{-0.4em}
\caption{Ablation of Approximated DPPS on the 5-Armed Logistic Bandit ($T = 3{,}000$, 40 seeds). (a) Reservoir capacity $B_{\mathrm{batch}} \in \{8, 16, 32, 64, 128, 3000\}$ at $K_{\mathrm{prior}} = 10$: Uncentered Reservoir DPPS follows the monotone subsampling decay of Theorem~\ref{thm:dpps_regret} ($160.1 \to 33.5$), while Control-Variate centering removes empirical subsampling bias already at $B_{\mathrm{batch}} = 32$ ($35.1 \pm 2.9$, with $0.0\%$ starvation across all six capacities). (b) Truncation depth $K_{\mathrm{prior}} \in \{1, 2, 5, 10, 25, 50\}$ at $B_{\mathrm{batch}} = 32$, confirming stable regret ($33.5$--$44.1$) down to $K_{\mathrm{prior}} = 1$.}
\label{fig:batch_ablation}
\end{figure*}

\begin{table*}[t]
\centering
\vspace{0.5em}
\caption{Wall-clock per-arm decision latency ($\mu\mathrm{s}$, Python~3.14 / NumPy~2.4 on Apple Silicon CPU) as arm history size $N$ grows from $10$ to $10{,}000$. Laplace-TS resets $\hat{\theta}_0 = \mu_0$ per call to time full MAP optimization; Exact DPPS uses uncentered full-history weights while Approximated DPPS includes control-variate centering.}
\label{tab:latency_benchmarks}
\vspace{0.2em}
\resizebox{0.96\textwidth}{!}{%
\begin{tabular}{rcccccc}
\toprule
\textbf{History $N$} & \textbf{Exact DPPS ($K_{\mathrm{prior}}=100$)} & \textbf{NPTS (Full History)} & \textbf{Laplace-TS (L-BFGS-B)} & \textbf{Laplace-TS (1D Newton)} & \textbf{Approx.\ DPPS ($B=32, K_{\mathrm{prior}}=10$)} & \textbf{Conjugate Gaussian-TS} \\
\midrule
$10$ & $83.7\;\mu\mathrm{s}$ & $11.5\;\mu\mathrm{s}$ & $186.0\;\mu\mathrm{s}$ & $9.3\;\mu\mathrm{s}$ & $\mathbf{37.0\;\mu\mathrm{s}}$ & $4.2\;\mu\mathrm{s}$ \\
$100$ & $91.6\;\mu\mathrm{s}$ & $12.4\;\mu\mathrm{s}$ & $231.5\;\mu\mathrm{s}$ & $10.5\;\mu\mathrm{s}$ & $\mathbf{31.7\;\mu\mathrm{s}}$ & $3.6\;\mu\mathrm{s}$ \\
$1{,}000$ & $110.5\;\mu\mathrm{s}$ & $43.3\;\mu\mathrm{s}$ & $207.6\;\mu\mathrm{s}$ & $8.5\;\mu\mathrm{s}$ & $\mathbf{32.8\;\mu\mathrm{s}}$ & $3.3\;\mu\mathrm{s}$ \\
$5{,}000$ & $212.4\;\mu\mathrm{s}$ & $138.3\;\mu\mathrm{s}$ & $204.2\;\mu\mathrm{s}$ & $8.4\;\mu\mathrm{s}$ & $\mathbf{32.9\;\mu\mathrm{s}}$ & $3.3\;\mu\mathrm{s}$ \\
$10{,}000$ & $332.1\;\mu\mathrm{s}$ & $260.0\;\mu\mathrm{s}$ & $204.1\;\mu\mathrm{s}$ & $8.4\;\mu\mathrm{s}$ & $\mathbf{32.6\;\mu\mathrm{s}}$ & $3.2\;\mu\mathrm{s}$ \\
\bottomrule
\end{tabular}%
}
\vspace{-0.3em}
\end{table*}

Experiment~3 evaluates a 5-armed Bernoulli bandit with means $\boldsymbol{\mu} = [0.85, 0.80, 0.75, 0.60, 0.40]$ ($\Delta_{\min} = 0.05$; Figure~\ref{fig:empirical_regret}c) using $F_{0a} = \mathrm{Clip}_{[0,1]}(\mathcal{N}(0.7, 0.35^2))$ ($\alpha = 1.0$, which places atom mass $\approx 0.196$ at $1.0$ as required by Assumption~\ref{ass:support}(ii)). Under a sparse prior $\mathcal{N}(-1.2, 0.5)$ typical of click-through-rate models \citep{chapelle2011empirical}, logistic Laplace-TS freezes on a suboptimal arm in $37.5\%$ of seeds (15/40 runs; $89.9 \pm 14.0$), consistent in order of magnitude with an illustrative two-armed $m_0 = 1$ calculation ($35.9\%$; Appendix~\ref{app:proof_thm1}). Under a neutral $\mathcal{N}(0, 1)$ prior, concave logistic Laplace-TS exhibits $0.0\%$ starvation ($33.1 \pm 3.2$), matching the finite-horizon scope of Theorem~\ref{thm:laplace_failure}(b). Approximated DPPS ($B_{\mathrm{batch}} = 32, K_{\mathrm{prior}} = 10$, CV) achieves $35.1 \pm 2.9$ ($0.0\%$ starvation), performing within one standard error of Full-History DPPS ($33.0 \pm 2.8$) and the exact Beta$(1,1)$ conjugate Bernoulli oracle ($31.0 \pm 3.1$), while outperforming oracle-bound NPTS ($40.9 \pm 3.6$) and Gaussian-TS ($45.2 \pm 2.9$).

Figure~\ref{fig:batch_ablation}(a) compares Uncentered and Control-Variate Vitter reservoirs across $B_{\mathrm{batch}} \in \{8, 16, 32, 64, 128, 3000\}$ at $K_{\mathrm{prior}} = 10$. Uncentered reservoir sampling traces the exponential subsampling decay predicted by Theorem~\ref{thm:dpps_regret}, decreasing monotonically from $160.1 \pm 12.5$ ($B=8$), $114.5 \pm 8.9$ ($B=16$), $107.1 \pm 8.0$ ($B=32$), $76.0 \pm 5.8$ ($B=64$), and $53.3 \pm 3.9$ ($B=128$) to $33.5 \pm 2.5$ ($B=T$). Control-Variate centering (Proposition~\ref{prop:cv_dpps}) removes the empirical subsampling offset even for small buffers, yielding $49.7 \pm 3.7$ ($B=8$), $37.9 \pm 1.9$ ($B=16$), $35.1 \pm 2.9$ ($B=32$), $35.5 \pm 2.5$ ($B=64$), $33.2 \pm 2.0$ ($B=128$), and $33.5 \pm 2.5$ ($B=T$), with $0.0\%$ starvation across every capacity. Varying the truncation depth $K_{\mathrm{prior}} \in \{1, 2, 5, 10, 25, 50\}$ at $B_{\mathrm{batch}} = 32$ (Figure~\ref{fig:batch_ablation}b) likewise yields stable regret ($40.2 \pm 4.0$, $44.1 \pm 4.6$, $34.3 \pm 2.2$, $35.1 \pm 2.9$, $33.5 \pm 2.6$, $35.7 \pm 3.6$; $0.0\%$ starvation for $K_{\mathrm{prior}} \in \{5, 10, 25\}$ and $2.5\%$ [1/40] at $K_{\mathrm{prior}} \in \{1, 2, 50\}$).

Finally, Table~\ref{tab:latency_benchmarks} (complemented by the asymptotic summary in Table~\ref{tab:complexity_comparison}, Appendix~\ref{app:runtime_analysis}) profiles per-arm decision latency as history length $N$ grows over three orders of magnitude. Full-History DPPS and NPTS grow linearly with $N$, reaching $332.1\;\mu\mathrm{s}$ and $260.0\;\mu\mathrm{s}$ at $N = 10{,}000$, whereas Approximated DPPS remains flat between $31.7\;\mu\mathrm{s}$ and $37.0\;\mu\mathrm{s}$ ($32.6\;\mu\mathrm{s}$ at $N = 10{,}000$), delivering a $10.2\times$ speedup over Full-History DPPS, an $8.0\times$ speedup over NPTS, and a $6.3\times$ speedup over L-BFGS-B Laplace-TS ($204.1\;\mu\mathrm{s}$).

\section{CONCLUSION}
\label{sec:conclusion}

We studied constant-time nonparametric posterior sampling for stochastic bandits with general reward distributions. On the negative side, we showed that local curvature approximations in Laplace-TS suffer unconditional linear regret when trapped at a smooth non-concave local mode, and exponential finite-horizon waiting times under early underestimation in concave logistic models. On the positive side, pairing Vitter's $\mathcal{O}(1)$ without-replacement reservoir with finite stick-breaking truncation preserves $K_{\mathrm{prior}}$-independent stochastic optimism, recovers logarithmic frequentist regret once reservoir capacity scales as $\Omega(\log T / \Delta_{\min}^2)$, unifies NPTS as a one-atom boundary limit, and benefits substantially from running-mean control-variate centering. Two natural directions remain open: establishing an unconditional optimal-arm coupling bound for persistent control-variate reservoirs at fixed capacity, and extending reservoir-based Dirichlet Process posteriors to contextual bandits and deep value functions \citep{vashishtha2026tmlr, vashishtha2026thesis, osband2016deep}.

\clearpage
\appendix
\onecolumn
\begin{center}
{\Large \bfseries SUPPLEMENTARY MATERIAL: PROOFS AND ALGORITHMIC DETAILS}
\end{center}
\vspace{1.0em}

This appendix contains full mathematical proofs and procedural pseudocode for all results in the main text:
\begin{itemize}\itemsep=2pt\parsep=0pt
    \item \textbf{Appendix~\ref{app:proof_thm1}:} Proof of Theorem~\ref{thm:laplace_failure}(a)--(b), Variational Stein Identity (Remark~\ref{rem:vi_pathology}), and Laplace-TS (Algorithm~\ref{alg:laplace_ts}).
    \item \textbf{Appendix~\ref{app:proof_thm2}:} Proof of Theorem~\ref{thm:dpps_anti_concentration} ($K_{\mathrm{prior}}$-Independent Anti-Concentration) and Stick-Breaking Truncation Bound.
    \item \textbf{Appendix~\ref{app:proof_thm3}:} Proof of Theorem~\ref{thm:dpps_regret} via Five Auxiliary Lemmas (Lemmas~\ref{lem:beta_tails}--\ref{lem:mbin_kinf}).
    \item \textbf{Appendix~\ref{app:proof_cv}:} Proof of Proposition~\ref{prop:cv_dpps} (Control-Variate Moments, Suboptimal Concentration, and Polynomial Lower Bound).
    \item \textbf{Appendix~\ref{app:proof_cor1}:} Proof of Corollary~\ref{cor:batch_logarithmic} and Unbounded Gaussian Base-Measure Tail Asymptotics.
    \item \textbf{Appendix~\ref{app:runtime_analysis}:} Summary Table of Asymptotic Time and Memory Complexity.
    \item \textbf{Appendix~\ref{app:algorithm_dpps}:} Procedural Pseudocode for Approximated DPPS (Algorithm~\ref{alg:approximated_dpps}).
\end{itemize}

\section{PROOF OF THEOREM 1: STALLING OF LAPLACE-TS}
\label{app:proof_thm1}

\subsection{Potential-Outcomes Tape Coupling and Laplace-TS Pseudocode}

To analyze adaptive pull counts cleanly without conditioning hazards, we work on a product probability space $(\Omega, \mathcal{F}, \mathbb{P})$ supporting two independent sequences:
\begin{enumerate}\itemsep=1pt\parsep=0pt
    \item An i.i.d.\ potential-outcomes reward tape $(R_{1,k})_{k \ge 1} \stackrel{\mathrm{iid}}{\sim} P_1^\star$, so that the $k$-th pull of Arm~1 returns $R_{1,k}$, with $n$-sample empirical mean $\bar{R}_n \triangleq \frac{1}{n}\sum_{k=1}^n R_{1,k}$.
    \item An i.i.d.\ Gaussian noise sequence $(Z_t)_{t=1}^T \stackrel{\mathrm{iid}}{\sim} \mathcal{N}(0, 1)$, so that whenever $N_1(t-1) = n \ge 1$, Laplace-TS forms $\tilde{\theta}_1(t) = \hat{\theta}_{1,n} + \sigma_{\mathrm{Lap},1}(n) Z_t$ (and $\tilde{\theta}_1(t) = \mu_0 + \sigma_0 Z_t$ when $n = 0$).
\end{enumerate}
Arm~2 yields a deterministic constant reward $\mu_2^\star$. Because any event defined solely in terms of $(R_{1,k})_{k \ge 1}$ is independent of $(Z_t)_{t=1}^T$, we can condition on a favorable or unfavorable reward-tape trajectory and still treat $(Z_t)_{t=1}^T$ as i.i.d.\ standard normal variables across all rounds $t \in \{1, \dots, T\}$. Algorithm~\ref{alg:laplace_ts} summarizes the Laplace-TS procedure.

\begin{algorithm}[ht]
\caption{Parametric Laplace Approximation Thompson Sampling (Laplace-TS)}
\label{alg:laplace_ts}
\begin{algorithmic}[1]
\State \textbf{Input:} Arms $K$, Gaussian prior $\mathcal{N}(\mu_0, \sigma_0^2)$, parametric likelihood $p(r \mid \theta)$ with mean map $g(\theta) = \mathbb{E}[r \mid \theta]$.
\State Initialize histories $\mathcal{H}_a \leftarrow \emptyset$ and warm-start mode $\hat{\theta}_a \leftarrow \mu_0$ for all $a \in \{1, \dots, K\}$.
\For{$t = 1, 2, \dots, T$}
    \For{each arm $a \in \{1, \dots, K\}$}
        \If{$|\mathcal{H}_a| == 0$}
            \State Draw from prior: $\tilde{\theta}_a(t) \sim \mathcal{N}(\mu_0, \sigma_0^2)$.
        \Else
            \State Update local MAP mode $\hat{\theta}_a$ (warm-started from previous $\hat{\theta}_a$) of $\mathcal{L}_a(\theta) = \sum_{r \in \mathcal{H}_a} \log p(r \mid \theta) - \frac{(\theta - \mu_0)^2}{2\sigma_0^2}$.
            \State Evaluate negative log-posterior Hessian curvature: $H_a \leftarrow -\mathcal{L}_a''(\hat{\theta}_a)$.
            \State Draw Laplace parameter sample: $\tilde{\theta}_a(t) \sim \mathcal{N}(\hat{\theta}_a, H_a^{-1})$.
        \EndIf
        \State Compute sampled mean index: $\tilde{\mu}_a(t) \leftarrow g(\tilde{\theta}_a(t))$ \quad (or known $\mu_a^\star$ for a deterministic baseline arm).
    \EndFor
    \State Select arm $A_t = \arg\max_{a \in \{1, \dots, K\}} \tilde{\mu}_a(t)$, observe $r_t \sim P^\star_{A_t}$, and update $\mathcal{H}_{A_t} \leftarrow \mathcal{H}_{A_t} \cup \{r_t\}$.
\EndFor
\end{algorithmic}
\end{algorithm}

\subsection{Proof of Theorem~\ref{thm:laplace_failure}(a): Unconditional Linear Regret}

Recall that $g(\theta) = 0.4\,e^{-\theta^2/2} + e^{-(\theta-4)^2/2}$, $\sigma = 0.1$ ($\sigma^2 = 0.01$), $\mu_0 = 0$, $\sigma_0^2 = 4$, and $\mu_2^\star = 0.70$. Its first two derivatives are
\begin{align}
    g'(\theta) &= -0.4\,\theta e^{-\theta^2/2} - (\theta - 4)e^{-(\theta-4)^2/2}, \\
    g''(\theta) &= 0.4(\theta^2 - 1)e^{-\theta^2/2} + \big((\theta - 4)^2 - 1\big)e^{-(\theta-4)^2/2}.
\end{align}
The proof proceeds in four steps: (1) locating the unique global maximizer $\theta_1^\star$ and showing $\{g(\theta) \ge 0.70\} \subseteq \{\theta > 3.1\}$; (2) bounding the probability of an anytime reward-tape concentration event $\mathcal{E}_{\mathrm{trap}}$; (3) verifying strict concavity and linear curvature growth on $[-0.3, 0.3]$ for every $n \ge 1$ on $\mathcal{E}_{\mathrm{trap}}$; and (4) union-bounding the $(K_T + 1)$-th pull over $t \le T$.

\paragraph{Step 1 (Global maximizer and level-set separation).}
Elementary bounds on each subinterval show that $g(\theta) < 0.70$ outside $(3.1, 4.9)$:
\begin{align*}
    \theta \le 1 &: \quad g(\theta) \le 0.4 + e^{-4.5} < 0.42 < 0.70, \\
    \theta \in [1, 2] &: \quad g(\theta) \le 0.4 e^{-0.5} + e^{-2} < 0.38 < 0.70, \\
    \theta \in [2, 3.0] &: \quad g(\theta) \le 0.4 e^{-2} + e^{-0.5} < 0.67 < 0.70, \\
    \theta \in [3.0, 3.1] &: \quad g(\theta) \le 0.4 e^{-4.5} + e^{-0.405} < 0.68 < 0.70, \\
    \theta \ge 4.9 &: \quad g(\theta) \le 0.4 e^{-4.9^2/2} + e^{-0.405} < 0.67 < 0.70.
\end{align*}
In particular, $\{g(\theta) \ge 0.70\} \subseteq \{\theta > 3.1\}$. Moreover, because $u \mapsto u e^{-u^2/2}$ decreases on $[1, \infty)$ and increases on $[0, 1]$, we have $g'(\theta) \ge -0.4(3.1)e^{-3.1^2/2} + 0.5 e^{-0.9^2/2} > 0.32 > 0$ on $[3.1, 3.5]$, while $g'(\theta) < 0$ on $[4.5, 4.9]$. On the middle interval $[3.5, 4.5]$, $(\theta-4)^2 - 1 \le -0.75$ implies
\[
    g''(\theta) \le 0.4(4.5^2 - 1)e^{-3.5^2/2} - 0.75 e^{-0.5^2/2} < -0.64 < 0.
\]
Since $g(4) = 1 + 0.4 e^{-8} > 1 > 0.70$, $g$ attains a unique global maximum on $\mathbb{R}$ at $\theta_1^\star \in (3.5, 4.5)$ (numerically $\theta_1^\star \approx 3.999462$, $\mu_1^\star = g(\theta_1^\star) \approx 1.000134$, $\Delta = \mu_1^\star - 0.70 \approx 0.300134$), so $\theta_1^\star$ is uniquely identifiable under $P_1^\star = \mathcal{N}(g(\theta_1^\star), \sigma^2)$.

\paragraph{Step 2 (Anytime reward-tape event).}
Define
\begin{equation}
    \mathcal{E}_{\mathrm{trap}} \triangleq \big\{\forall n \ge 1 : |\bar{R}_n - \mu_1^\star| \le 0.2\big\}.
\end{equation}
Because $\mu_1^\star \in (1.0, 1.001)$, $\mathcal{E}_{\mathrm{trap}}$ implies $\bar{R}_n \in [0.800, 1.201]$ for every $n \ge 1$. Using $\bar{R}_n - \mu_1^\star \sim \mathcal{N}(0, \sigma^2/n)$ and the Gaussian tail inequality $Q(z) = \mathbb{P}(\mathcal{N}(0,1) > z) \le \frac{1}{2}e^{-z^2/2}$ for $z > 0$, a union bound over $n \ge 1$ yields
\begin{equation}
    \mathbb{P}(\mathcal{E}_{\mathrm{trap}}^c) \le \sum_{n=1}^\infty 2\,Q\!\left(\frac{0.2\sqrt{n}}{0.1}\right) \le \sum_{n=1}^\infty e^{-2n} = \frac{e^{-2}}{1 - e^{-2}} \le 0.1566,
\end{equation}
and therefore $\mathbb{P}(\mathcal{E}_{\mathrm{trap}}) \ge 0.8434$, independently of $T$.

\paragraph{Step 3 (Uniform local concavity and mode trapping).}
Up to an additive constant independent of $\theta$, the $n$-sample log-posterior is $\mathcal{L}_n(\theta) = -\frac{n}{2\sigma^2}(g(\theta) - \bar{R}_n)^2 - \frac{\theta^2}{2\sigma_0^2}$, with derivatives
\begin{align}
    \mathcal{L}_n'(\theta) &= \frac{n}{\sigma^2}\big(\bar{R}_n - g(\theta)\big)g'(\theta) - \frac{\theta}{\sigma_0^2}, \\
    -\mathcal{L}_n''(\theta) &= \frac{n}{\sigma^2}\Big[\big(\bar{R}_n - g(\theta)\big)\big(-g''(\theta)\big) + \big(g'(\theta)\big)^2\Big] + \frac{1}{\sigma_0^2}.
\end{align}
On the interval $\mathcal{I} = [-0.3, 0.3]$, we have $g(\theta) \le 0.4 + e^{-3.7^2/2} < 0.402$ and $g''(\theta) \le -0.4(1 - 0.09)e^{-0.045} + (4.3^2 - 1)e^{-3.7^2/2} < -0.329 < 0$. Consequently, whenever $\bar{R}_n \in [0.800, 1.201]$, we have $\bar{R}_n - g(\theta) \ge 0.398 > 0$ and
\begin{equation}
    -\mathcal{L}_n''(\theta) \ge \frac{n}{0.01}(0.398)(0.329) + \frac{1}{4} > 13.0\,n \ge 10\,n \triangleq c_H n \qquad (\forall \theta \in \mathcal{I},\; n \ge 1).
\end{equation}
At the endpoints of $(0, 0.02)$, $g'(0) = 4e^{-8} > 0$ gives $\mathcal{L}_n'(0) > 0$, while $g'(0.02) = -0.008 e^{-0.0002} + 3.98 e^{-3.98^2/2} < -0.0065 < 0$ gives $\mathcal{L}_n'(0.02) < 0$ (and likewise $\mathcal{L}_n'(-0.3) > 4.3 n > 0$, $\mathcal{L}_n'(0.3) < -4.3 n < 0$). Thus, on $\mathcal{E}_{\mathrm{trap}}$, $\mathcal{L}_n$ is strictly concave on $\mathcal{I}$ for every $n \ge 1$ and admits a unique local maximizer $\hat{\theta}_{1,n} \in (0, 0.02)$ with Laplace variance $\sigma_{\mathrm{Lap},1}^2(n) \le (c_H n)^{-1} = (10 n)^{-1}$. Both pure Newton iterations and monotone line-search L-BFGS-B initialized at $\theta^{(0)} = 0$ and warm-started at $\hat{\theta}_{1,n-1} \in (0, 0.02)$ remain strictly inside $\mathcal{I}$ and converge to $\hat{\theta}_{1,n}$ for every $n \ge 1$.

\paragraph{Step 4 (Exponential wake-up decay and unconditional linear regret).}
On $\mathcal{E}_{\mathrm{trap}}$ with $N_1(t-1) = n \ge 1$, Step~1 implies $\{g(\tilde{\theta}_1(t)) \ge 0.70\} \subseteq \{\tilde{\theta}_1(t) > 3.1\}$. Since $\hat{\theta}_{1,n} \le 0.3$ and $\sigma_{\mathrm{Lap},1}(n) \le (c_H n)^{-1/2}$, this requires $Z_t > (3.1 - 0.3)\sqrt{c_H n} = 2.8\sqrt{c_H n}$, so
\begin{equation}
    p(n) \le Q\!\left(2.8\sqrt{c_H n}\right) \le \frac{1}{2}\exp(-c_1 n), \qquad c_1 \triangleq \frac{1}{2}(2.8)^2 c_H = 39.2.
\end{equation}
Fix $T \ge 2$ and set $K_T \triangleq \lceil \frac{2}{c_1}\log T \rceil \ge 1$. For the event $\{N_1(T) > K_T\}$ to occur, there must exist a round $t \in \{K_T+1, \dots, T\}$ at which Arm~1 is pulled for the $(K_T+1)$-th time; at that round, $N_1(t-1) = K_T$, and hence $Z_t > 2.8\sqrt{c_H K_T}$ on $\mathcal{E}_{\mathrm{trap}}$. Because $\mathcal{E}_{\mathrm{trap}}$ is independent of $(Z_t)_{t=1}^T$,
\begin{equation}
    \mathbb{P}\!\left(N_1(T) > K_T \;\middle|\; \mathcal{E}_{\mathrm{trap}}\right) \le \sum_{t=K_T+1}^T \mathbb{P}\!\left(Z_t > 2.8\sqrt{c_H K_T}\right) \le \frac{T - K_T}{2} e^{-c_1 K_T} \le \frac{1}{2T}.
\end{equation}
Since $R(T) = \Delta\,\mathbb{E}[T - N_1(T)]$ with $T - N_1(T) \ge 0$, for all $T \ge 4$ (where $K_T \le T/2$ and $1 - \frac{1}{2T} \ge \frac{7}{8}$),
\begin{equation}
    \mathbb{E}[R(T)] \ge \mathbb{P}(\mathcal{E}_{\mathrm{trap}})\!\left(1 - \frac{1}{2T}\right)\!\Delta(T - K_T) \ge 0.8434 \times \frac{7}{8} \times \frac{1}{2}\Delta T > 0.36\,\Delta T = \Omega(\Delta T).
\end{equation}

\subsection{Proof of Theorem~\ref{thm:laplace_failure}(b): Finite-Horizon Logistic Stalling}

Let $R_{1,k} \stackrel{\mathrm{iid}}{\sim} \mathrm{Bernoulli}(0.85)$, Arm~2 pay deterministic $\mu_2^\star = 0.50$ ($\theta_2^\star = 0, \Delta = 0.35$), and $\theta_1 \sim \mathcal{N}(\mu_0, \sigma_0^2)$ with $\sigma_0^2 \le 1$. Given $s_1 = \sum_{k=1}^{m_0} R_{1,k}$, the strictly concave log-posterior $\mathcal{L}(\theta) = s_1\theta - m_0\log(1+e^\theta) - \frac{(\theta-\mu_0)^2}{2\sigma_0^2}$ has unique maximizer $\hat{\theta}_{1,m_0}$ solving $f(\hat{\theta}_{1,m_0}) = s_1$, where $f(\theta) \triangleq m_0\sigma(\theta) + (\theta - \mu_0)/\sigma_0^2$ is strictly increasing.

By the assumed lower bound $m_0 \ge \max\big(7, \lceil 10\sigma_0^{-2}(\log 9 + \mu_0)\rceil, \lceil \frac{4}{3}\sigma_0^{-2}(-\mu_0 - \log 3)\rceil\big)$, the endpoints satisfy
\[
    f(-\log 9) = \frac{m_0}{10} - \frac{\log 9 + \mu_0}{\sigma_0^2} \ge 0, \qquad f(-\log 3) = \frac{m_0}{4} - \frac{\log 3 + \mu_0}{\sigma_0^2} \le m_0,
\]
and $f(-\log 3) - f(-\log 9) = 0.15 m_0 + \sigma_0^{-2}\log 3 > 1$. Hence $[f(-\log 9), f(-\log 3)] \subseteq [0, m_0]$ contains at least one integer, ensuring $p_0(m_0) = \mathbb{P}(\mathcal{E}_{\mathrm{under}}(m_0)) > 0$ independently of $T$. By monotonicity of $f$, $\mathcal{E}_{\mathrm{under}}(m_0)$ implies $\hat{\theta}_{1,m_0} \in [-\log 9, -\log 3]$, so $\sigma(\hat{\theta}_{1,m_0}) \in [0.10, 0.25]$, $\sigma(\hat{\theta}_{1,m_0})(1 - \sigma(\hat{\theta}_{1,m_0})) \ge 0.09$, and $\sigma_{\mathrm{Lap},1}^2(m_0) \le (0.09 m_0 + \sigma_0^{-2})^{-1}$.

At pull count $N_1(t-1) = m_0$, beating deterministic Arm~2 ($\theta_2^\star = 0$) requires $\tilde{\theta}_1(t) > 0$, hence $Z_t > (\log 3)\sqrt{0.09 m_0 + \sigma_0^{-2}}$. The single-step wake-up probability therefore satisfies
\begin{equation}
    p(m_0) = Q\!\left(\frac{-\hat{\theta}_{1,m_0}}{\sigma_{\mathrm{Lap},1}(m_0)}\right) \le \frac{1}{2}\exp\!\left(-\frac{(\log 3)^2}{2}(0.09 m_0 + \sigma_0^{-2})\right) \le \exp(-c_1^{\mathrm{log}} m_0),
\end{equation}
where $c_1^{\mathrm{log}} = 0.045(\log 3)^2 \approx 0.0543$. On $\{\tau_{m_0} < \infty\} \cap \mathcal{E}_{\mathrm{under}}(m_0)$, the inter-pull waiting time $\tau_{m_0+1} - \tau_{m_0}$ follows a $\mathrm{Geometric}(p(m_0))$ law of mean $1/p(m_0) \ge \exp(c_1^{\mathrm{log}} m_0)$. Moreover, $\{N_1(T) > m_0\} \cap \mathcal{E}_{\mathrm{under}}(m_0) \subseteq \mathcal{E}_{\mathrm{under}}(m_0) \cap \bigcup_{t=1}^T \{Z_t > (\log 3)\sqrt{0.09 m_0 + \sigma_0^{-2}}\}$, so tape independence yields
\[
    \mathbb{P}\!\left(N_1(T) > m_0 \;\middle|\; \mathcal{E}_{\mathrm{under}}(m_0)\right) \le T\exp(-c_1^{\mathrm{log}} m_0) \le \frac{1}{2}
\]
for every horizon $m_0 < T \le \frac{1}{2}\exp(c_1^{\mathrm{log}} m_0)$ (for $\mu_0 = 0, \sigma_0^2 = 1$, this window is non-empty for $m_0 \ge 100$, e.g., $T \le 1{,}726$ at $m_0 = 150$ and $T \le 26{,}092$ at $m_0 = 200$). Thus $\mathbb{E}[R(T)] \ge \frac{1}{2} p_0(m_0)\Delta(T - m_0)$. \hfill $\blacksquare$

\paragraph{Illustrative two-armed calculation for Experiment~3 ($\mu_0 = -1.2, \sigma_0^2 = 0.5, \theta_2^\star = \log 4 \approx 1.3863$).}
In a simplified two-armed comparison against fixed threshold $\theta_2^\star = \log 4$ after $m_0 = 1$ pull: when $s_1 = 0$ (probability $0.15$), $\hat{\theta}_1 = -1.3065$, $\sigma_{\mathrm{Lap},1} = 0.6792$, $p_{\mathrm{wake}} = 3.68\times 10^{-5}$, and $(1 - p_{\mathrm{wake}})^{2999} = 0.8956$; when $s_1 = 1$ (probability $0.85$), $\hat{\theta}_1 = -0.8497$, $\sigma_{\mathrm{Lap},1} = 0.6727$, $p_{\mathrm{wake}} = 4.44\times 10^{-4}$, and $(1 - p_{\mathrm{wake}})^{2999} = 0.2642$. Weighting by $(0.15, 0.85)$ gives $35.9\%$, matching the order of magnitude of the $37.5\%$ ($15/40$) starvation rate observed in the 5-armed experiment.

\paragraph{Proof of 1D Variational Stein Identity (Remark~\ref{rem:vi_pathology}).}
For $q(\theta) = \mathcal{N}(\mu, \sigma_q^2)$, maximizing the ELBO $\mathbb{E}_{Z \sim \mathcal{N}(0,1)}[\mathcal{L}_n(\mu + \sigma_q Z)] + \frac{1}{2}\log(2\pi e \sigma_q^2)$ over $\sigma_q > 0$ gives the first-order condition $\mathbb{E}[Z \mathcal{L}_n'(\mu + \sigma_q Z)] + \sigma_q^{-1} = 0$. Applying Stein's identity $\mathbb{E}[Z \mathcal{L}_n'(\mu + \sigma_q Z)] = \sigma_q \mathbb{E}_q[\mathcal{L}_n''(\theta)]$ yields $\sigma_{\mathrm{VI}}^2 = 1 / \mathbb{E}_q[-\mathcal{L}_n''(\theta)]$.

\section{PROOF OF THEOREM 2: \texorpdfstring{$K_{\mathrm{prior}}$}{K\_prior}-INDEPENDENT ANTI-CONCENTRATION}
\label{app:proof_thm2}

\subsection{Stick-Breaking Truncation Bound}

Couple the exact prior random measure $G = \sum_{j=1}^\infty w_j \delta_{\phi_j}$ ($w_j = V_j' \prod_{l<j}(1-V_l')$, $V_j' \stackrel{\mathrm{iid}}{\sim} \mathrm{Beta}(1, \alpha)$) and its $K_{\mathrm{prior}}$-truncated counterpart $G^{(K_{\mathrm{prior}})} = \sum_{j=1}^{K_{\mathrm{prior}}} \bar{w}_{\mathrm{prior},j} \delta_{\phi_j}$ on the same atoms and first $K_{\mathrm{prior}}-1$ sticks by setting the truncated terminal stick $\bar{V}_{K_{\mathrm{prior}}}' = 1$ (while keeping $V_{K_{\mathrm{prior}}}' \sim \mathrm{Beta}(1, \alpha)$ in $G$). Then $\bar{w}_{\mathrm{prior},j} = w_j$ for $j < K_{\mathrm{prior}}$ and $\bar{w}_{\mathrm{prior},K_{\mathrm{prior}}} = w_{K_{\mathrm{prior}}} + R_{K_{\mathrm{prior}}}$, where $R_{K_{\mathrm{prior}}} = \sum_{j > K_{\mathrm{prior}}} w_j = \prod_{j=1}^{K_{\mathrm{prior}}}(1 - V_j')$. For every measurable set $A \subseteq \mathcal{R}$, $|G(A) - G^{(K_{\mathrm{prior}})}(A)| \le R_{K_{\mathrm{prior}}}$, and $\mathbb{E}[1 - V_j'] = \frac{\alpha}{\alpha+1}$ gives
\begin{equation}
    \mathbb{E}\!\left[\|G - G^{(K_{\mathrm{prior}})}\|_{\mathrm{TV}}\right] \le \mathbb{E}[R_{K_{\mathrm{prior}}}] = \left(\frac{\alpha}{\alpha + 1}\right)^{K_{\mathrm{prior}}} \qquad (\forall K_{\mathrm{prior}} \ge 1).
    \label{eq:stick_tv_exact}
\end{equation}
Note, however, that Theorems~\ref{thm:dpps_anti_concentration} and~\ref{thm:dpps_regret} do not rely on taking $K_{\mathrm{prior}}$ large: both hold directly for all $K_{\mathrm{prior}} \ge 1$.

\subsection{Proof of Theorem~\ref{thm:dpps_anti_concentration}}

\paragraph{Step 1 ($K_{\mathrm{prior}}$-independent prior optimism).}
When $K_{\mathrm{prior}} = 1$, $\bar{w}_{\mathrm{prior},1} = 1$ and $\tilde{\mu}_{a^\star,\mathrm{prior}} = \phi_1 \ge \mu^\star + 2\delta > \mu^\star + \frac{3}{2}\delta$ with probability $p_\delta \ge c_{\mathrm{tail}}\,p_\delta\,\eta^\alpha$.

Now assume $K_{\mathrm{prior}} \ge 2$. Isolating the first stick $\bar{w}_{\mathrm{prior},1} = V_1' \sim \mathrm{Beta}(1, \alpha)$, we factor the remaining sticks as
\begin{equation}
    \tilde{\mu}_{a^\star,\mathrm{prior}} = V_1'\phi_1 + (1 - V_1')\,\tilde{\mu}_{\mathrm{tail}}, \qquad \tilde{\mu}_{\mathrm{tail}} \triangleq \sum_{j=2}^{K_{\mathrm{prior}}} \tilde{w}_j \phi_j,
\end{equation}
where $\tilde{w}_j = \bar{w}_{\mathrm{prior},j} / (1 - V_1') = V_j' \prod_{l=2}^{j-1}(1 - V_l')$ (with $\bar{V}_{K_{\mathrm{prior}}}' = 1$) satisfies $\tilde{w}_j \ge 0$ and $\sum_{j=2}^{K_{\mathrm{prior}}} \tilde{w}_j = 1$. Conditioned on $\tilde{w} = (\tilde{w}_2, \dots, \tilde{w}_{K_{\mathrm{prior}}})$, the atoms $\phi_2, \dots, \phi_{K_{\mathrm{prior}}} \stackrel{\mathrm{iid}}{\sim} F_{0a^\star}$ have mean $m_0$ and variance $v_0 < \infty$, so
\begin{equation}
    \mathbb{E}[\tilde{\mu}_{\mathrm{tail}} \mid \tilde{w}] = m_0, \qquad \Var(\tilde{\mu}_{\mathrm{tail}} \mid \tilde{w}) = v_0 \sum_{j=2}^{K_{\mathrm{prior}}} \tilde{w}_j^2 \le v_0 \left(\sum_{j=2}^{K_{\mathrm{prior}}} \tilde{w}_j\right)^2 = v_0.
\end{equation}
If $\mathrm{supp}(F_{0a^\star}) \subseteq [0, \infty)$, then $\tilde{\mu}_{\mathrm{tail}} \ge 0 = -M_0$ almost surely ($c_{\mathrm{tail}} = 1$). Otherwise ($v_0 > 0$), Cantelli's inequality yields
\begin{equation}
    \mathbb{P}\!\left(\tilde{\mu}_{\mathrm{tail}} \ge m_0 - \sqrt{v_0} \;\middle|\; \tilde{w}\right) \ge 1 - \frac{\Var(\tilde{\mu}_{\mathrm{tail}} \mid \tilde{w})}{\Var(\tilde{\mu}_{\mathrm{tail}} \mid \tilde{w}) + v_0} \ge \frac{1}{2} = c_{\mathrm{tail}},
\end{equation}
and integrating over $\tilde{w}$ gives $\mathbb{P}(\tilde{\mu}_{\mathrm{tail}} \ge -M_0) \ge c_{\mathrm{tail}}$ for every $K_{\mathrm{prior}} \ge 2$. Since $\mu^\star \in [0, 1]$, $\delta > 0$, and $M_0 \ge 0$, we have $\mu^\star + 2\delta + M_0 > 0$. By mutual independence of $\phi_1$, $\tilde{\mu}_{\mathrm{tail}}$, and $V_1' \sim \mathrm{Beta}(1, \alpha)$, the event $\mathcal{E}_{\mathrm{prior}} \triangleq \{\phi_1 \ge \mu^\star + 2\delta,\; \tilde{\mu}_{\mathrm{tail}} \ge -M_0,\; V_1' \ge 1 - \eta\}$ has probability $\mathbb{P}(\mathcal{E}_{\mathrm{prior}}) \ge c_{\mathrm{tail}}\,p_\delta\,\eta^\alpha$, and on $\mathcal{E}_{\mathrm{prior}}$:
\begin{equation}
    \tilde{\mu}_{a^\star,\mathrm{prior}} \ge (1 - \eta)(\mu^\star + 2\delta) - \eta M_0 = \mu^\star + 2\delta - \eta(\mu^\star + 2\delta + M_0) \ge \mu^\star + \frac{3}{2}\delta.
\end{equation}

\paragraph{Step 2 (Empirical lower bound and Beta stochastic dominance).}
Since rewards lie in $[0, 1]$, $\tilde{\mu}_{a^\star,\mathrm{emp}}^{\mathrm{unc}}(t) \ge 0$ a.s.\ ($L = 0$), while in control-variate mode~\eqref{eq:dpps_cv}, $\bar{Y}_{a^\star} \ge 0$, $\sqrt{B_t/N_{a^\star}} \le 1$, and $|\mathcal{D}_{a^\star,i} - \bar{R}_{\mathcal{D}_{a^\star}}| \le 1$ imply $\tilde{\mu}_{a^\star,\mathrm{emp}}^{\mathrm{CV}}(t) \ge -1$ a.s.\ ($L = 1$). When $B_t = 0$, $W_{\mathrm{prior}} = 1 \ge \gamma$. For $1 \le B_t \le B_{\mathrm{batch}}$, representing Beta laws via independent Gamma variables $X \sim \mathrm{Gamma}(\alpha, 1)$, $Y_1 \sim \mathrm{Gamma}(B_t, 1)$, and $Y_2 \sim \mathrm{Gamma}(B_{\mathrm{batch}} - B_t, 1)$ gives $\frac{X}{X + Y_1} \ge \frac{X}{X + Y_1 + Y_2}$, so $W_{\mathrm{prior}} \sim \mathrm{Beta}(\alpha, B_t)$ stochastically dominates $\mathrm{Beta}(\alpha, B_{\mathrm{batch}})$. On $\mathcal{E}_{\mathrm{prior}} \cap \{W_{\mathrm{prior}} \ge \gamma\}$,
\begin{equation}
    \tilde{\mu}_{a^\star}(t) \ge (1 - W_{\mathrm{prior}})(-L) + W_{\mathrm{prior}}\!\left(\mu^\star + \frac{3}{2}\delta\right) = W_{\mathrm{prior}}\!\left(\mu^\star + \frac{3}{2}\delta + L\right) - L \ge \mu^\star.
\end{equation}
Conditioning on $\mathcal{G}_{t-1}$ and using independence of $\mathcal{E}_{\mathrm{prior}}$ and $W_{\mathrm{prior}}$ completes the proof. \hfill $\blacksquare$

\section{PROOF OF THEOREM 3: FREQUENTIST REGRET BOUND}
\label{app:proof_thm3}

\paragraph{Proof Roadmap.}
Following the standard Agrawal--Goyal coupling (Step~1), we split $\mathbb{E}[N_a(T)]$ into a suboptimal over-estimation sum (Term~II) and an optimal-arm coupling sum $\sum_{s=0}^{T-1}\mathbb{E}[(1-p_s^\star)/p_s^\star]$ (Term~I). Term~II (Step~2) is controlled by combining Hoeffding's inequality on $\bar{Y}_{a,N_a}$, a tape-indexed Serfling inequality on the without-replacement reservoir mean $\bar{Y}_{a,B_t}$, and explicit Chernoff bounds for Dirichlet and Beta weights (Lemmas~\ref{lem:beta_tails}--\ref{lem:dirichlet_chernoff}). The main technical work lies in Term~I when $s \ge s_0$ and the active sample mean $\bar{Y}_{a^\star,B}$ suffers a downward large deviation (Step~3): we lower-bound $p_s^\star$ by rounding rewards down to a finite $M$-bin grid, tilting the underlying Gamma representation to match the empirical-likelihood exponent $\mathcal{K}_{\mathrm{inf}}$ (Lemmas~\ref{lem:gamma_box}--\ref{lem:mbin_kinf}), and showing via a $\lambda$-grid plus Hoeffding argument (Lemma~\ref{lem:kinf_moment}) that $\mathbb{E}[e^{B\mathcal{K}_{\mathrm{inf}}}\mathbb{I}\{\bar{X}_B < \tilde{\tau}\}]$ decays exponentially in $B\Delta_a^2$.

\subsection{Auxiliary Probabilistic Lemmas}

\begin{lemma}[Beta Tail Bounds]
\label{lem:beta_tails}
For every $\alpha > 0$, integer $n \ge 1$, and $\epsilon, u \in (0, 1]$:
\begin{enumerate}\itemsep=1pt\parsep=0pt
    \item[(a)] $\mathbb{P}(\mathrm{Beta}(\alpha, n) \ge \epsilon) \le 2^\alpha \exp(-n\epsilon/3)$.
    \item[(b)] $\mathbb{P}(\mathrm{Beta}(\alpha, n) \ge u) \ge c_\alpha (n+1)^{-(1-\alpha)_+}(1-u)^n$, where $c_\alpha = 1$ for $\alpha \ge 1$ and $c_\alpha = 1/\Gamma(\alpha)$ for $0 < \alpha < 1$.
\end{enumerate}
\end{lemma}

\begin{proof}
For~(a), write $W = \frac{X}{X+Y}$ with independent $X \sim \mathrm{Gamma}(\alpha, 1)$ and $Y \sim \mathrm{Gamma}(n, 1)$, so $\{W \ge \epsilon\} = \{(1-\epsilon)X - \epsilon Y \ge 0\}$. Applying Markov's inequality with tilt $\tilde{\lambda} = 1/2$ (noting $\frac{1}{2}(1-\epsilon) < 1$) and using $\log(1+x) \ge \frac{2}{3}x$ on $[0, 1/2]$ gives
\begin{equation}
    \mathbb{P}(W \ge \epsilon) \le \mathbb{E}\!\left[e^{\frac{1}{2}(1-\epsilon)X}\right]\mathbb{E}\!\left[e^{-\frac{1}{2}\epsilon Y}\right] = \left(\frac{2}{1+\epsilon}\right)^\alpha \left(1 + \frac{\epsilon}{2}\right)^{-n} \le 2^\alpha \exp\!\left(-\frac{n\epsilon}{3}\right).
\end{equation}
For~(b), when $\alpha \ge 1$, $\mathrm{Beta}(\alpha, n)$ stochastically dominates $\mathrm{Beta}(1, n)$, whose survival function is $(1-u)^n$. When $0 < \alpha < 1$, $w^{\alpha-1} \ge 1$ on $(0, 1]$ implies $\int_u^1 w^{\alpha-1}(1-w)^{n-1}dw \ge \frac{1}{n}(1-u)^n$; applying Gautschi's inequality $\frac{\Gamma(\alpha+n)}{\Gamma(n+1)} \ge (n+1)^{\alpha-1}$ gives
\[
    \mathbb{P}(\mathrm{Beta}(\alpha, n) \ge u) \ge \frac{\Gamma(\alpha+n)}{\Gamma(\alpha)\Gamma(n+1)}(1-u)^n \ge \frac{1}{\Gamma(\alpha)}(n+1)^{\alpha-1}(1-u)^n. \qedhere
\]
\end{proof}

\begin{lemma}[Dirichlet Simplex Concentration]
\label{lem:dirichlet_chernoff}
Let $B \ge 1$, $r_1, \dots, r_B \in [0, 1]$ with sample mean $\bar{r} = \frac{1}{B}\sum_{i=1}^B r_i$, $w \sim \Dir(1, \dots, 1)$ on $\Delta^{B-1}$, and $\epsilon \in (0, 1]$. Then
\begin{equation}
    \mathbb{P}\!\left(\sum_{i=1}^B w_i(r_i - \bar{r}) \ge \epsilon\right) \le \exp\!\left(-\frac{B\epsilon^2}{1 + 4\epsilon^2}\right), \qquad \mathbb{P}\!\left(\left|\sum_{i=1}^B w_i(r_i - \bar{r})\right| \ge \epsilon\right) \le 2\exp\!\left(-\frac{B\epsilon^2}{1 + 4\epsilon^2}\right),
\end{equation}
and consequently, for any $N_a \ge B$, $\mathbb{P}\!\big(\sqrt{\frac{B}{N_a}}|\sum_{i=1}^B w_i(r_i - \bar{r})| \ge \epsilon\big) \le 2\exp(-N_a\epsilon^2 / 5)$.
\end{lemma}

\begin{proof}
The case $B = 1$ is trivial ($r_1 - \bar{r} = 0$). For $B \ge 2$, represent $w_i = E_i / \sum_{j=1}^B E_j$ with $E_i \stackrel{\mathrm{iid}}{\sim} \mathrm{Exp}(1)$ and set $x_i = r_i - \bar{r} \in [-1, 1]$, so $\sum_{i=1}^B x_i = 0$ and $\frac{1}{B}\sum_{i=1}^B x_i^2 \le \frac{1}{4}$ by Popoviciu's inequality. Choose $\lambda = \frac{\epsilon}{2(1/4 + \epsilon^2)} > 0$. Because $x_i \le 1$, we have $\lambda(x_i - \epsilon) \le \frac{2\epsilon(1-\epsilon)}{1 + 4\epsilon^2} < \frac{1}{2}$ (as $1 + 4\epsilon^2 - 4\epsilon(1-\epsilon) = 8(\epsilon - \frac{1}{4})^2 + \frac{1}{2} > 0$). Using the elementary bound $-\log(1 - u) \le u + u^2$ valid for all $u \le 1/2$, Markov's inequality on $\{\sum_{i=1}^B E_i(x_i - \epsilon) \ge 0\}$ gives
\begin{equation}
    \log \mathbb{E}\!\left[e^{\lambda \sum_{i=1}^B E_i(x_i - \epsilon)}\right] = -\sum_{i=1}^B \log\big(1 - \lambda(x_i - \epsilon)\big) \le -\lambda B\epsilon + \lambda^2 B\!\left(\frac{1}{4} + \epsilon^2\right) = -\frac{B\epsilon^2}{1 + 4\epsilon^2}.
\end{equation}
Applying the same argument to $1 - r_i \in [0, 1]$ yields the two-sided bound. For $N_a \ge B$, substitute $\tilde{\epsilon} = \epsilon\sqrt{N_a/B}$ (the probability vanishes if $\tilde{\epsilon} > 1$, and $1 + 4\tilde{\epsilon}^2 \le 5$ if $\tilde{\epsilon} \le 1$).
\end{proof}

\begin{lemma}[Exponential Moment of $\mathcal{K}_{\mathrm{inf}}$]
\label{lem:kinf_moment}
Let $X_1, \dots, X_B \stackrel{\mathrm{iid}}{\sim} \tilde{P}$ on $[0, 1]$ with mean $\tilde{\mu} > \tilde{\tau} \in (0, 1)$ and gap $\underline{\delta} = \tilde{\mu} - \tilde{\tau} > 0$, and let
\[
    \mathcal{K}_{\mathrm{inf}}(\hat{P}_B, \tilde{\tau}) \triangleq \max_{\lambda \in [0, 1/(1-\tilde{\tau})]} \frac{1}{B}\sum_{i=1}^B \log\big(1 - \lambda(X_i - \tilde{\tau})\big).
\]
Whenever $B\underline{\delta} \ge 1$,
\begin{equation}
    \mathbb{E}\!\left[e^{B\mathcal{K}_{\mathrm{inf}}(\hat{P}_B, \tilde{\tau})}\,\mathbb{I}\{\bar{X}_B < \tilde{\tau}\}\right] \le \left(\frac{e^{\tilde{\tau}+\underline{\delta}}}{1 - e^{-\underline{\delta}}} + 1\right) e^{-\frac{7}{8}B\underline{\delta}^2}.
\end{equation}
\end{lemma}

\begin{proof}
Let $\lambda^\star \in [0, 1/(1-\tilde{\tau})]$ attain the maximum in $\mathcal{K}_{\mathrm{inf}}(\hat{P}_B, \tilde{\tau})$, and partition $\{\bar{X}_B < \tilde{\tau}\}$ into $\{\lambda^\star \ge \underline{\delta}\}$ and $\{\lambda^\star < \underline{\delta}\}$.
\begin{itemize}\itemsep=2pt\parsep=0pt
    \item \emph{Large tilt ($\lambda^\star \ge \underline{\delta}$):} Snap $\lambda^\star$ down to the grid point $\lambda_k = \lfloor B\lambda^\star \rfloor / B \in \{j/B : j \ge \lfloor B\underline{\delta}\rfloor\}$. Since $\frac{\partial}{\partial \lambda}\log(1 - \lambda(x - \tilde{\tau})) = \frac{\tilde{\tau} - x}{1 - \lambda(x - \tilde{\tau})} \le \tilde{\tau}$ for all $x \in [0, 1]$ and $\lambda \ge 0$, rounding $\lambda^\star$ down to $\lambda_k$ loses at most $\tilde{\tau}/B$ per observation:
    \[
        B\mathcal{K}_{\mathrm{inf}}(\hat{P}_B, \tilde{\tau}) \le \tilde{\tau} + \sum_{i=1}^B \log\big(1 - \lambda_k(X_i - \tilde{\tau})\big).
    \]
    Summing over all feasible grid indices $j \ge \lfloor B\underline{\delta}\rfloor$ and using $\mathbb{E}[1 - (j/B)(X_1 - \tilde{\tau})] = 1 - (j/B)\underline{\delta} \le e^{-(j/B)\underline{\delta}}$ yields
    \begin{equation}
        \mathbb{E}\!\left[e^{B\mathcal{K}_{\mathrm{inf}}}\mathbb{I}\{\lambda^\star \ge \underline{\delta}\}\right] \le e^{\tilde{\tau}} \sum_{j=\lfloor B\underline{\delta}\rfloor}^\infty e^{-j\underline{\delta}} \le \frac{e^{\tilde{\tau}+\underline{\delta}}}{1 - e^{-\underline{\delta}}}\,e^{-B\underline{\delta}^2}.
    \end{equation}
    \item \emph{Small tilt ($\lambda^\star < \underline{\delta}$ on $\{\bar{X}_B < \tilde{\tau}\}$):} Using $\log(1 - u) \le -u$, we have $B\mathcal{K}_{\mathrm{inf}} \le B\lambda^\star(\tilde{\tau} - \bar{X}_B) \le B\underline{\delta}(\tilde{\tau} - \bar{X}_B)$. Applying Hoeffding's lemma to $X_i \in [0, 1]$ gives
    \begin{equation}
        \mathbb{E}\!\left[e^{B\underline{\delta}(\tilde{\tau} - \bar{X}_B)}\right] = e^{-B\underline{\delta}^2}\!\left(\mathbb{E}\!\left[e^{\underline{\delta}(\tilde{\mu} - X_1)}\right]\right)^B \le \exp\!\left(-B\underline{\delta}^2 + \frac{1}{8}B\underline{\delta}^2\right) = e^{-\frac{7}{8}B\underline{\delta}^2}. \qedhere
    \end{equation}
\end{itemize}
\end{proof}

\begin{lemma}[Gamma Box Lower Bound]
\label{lem:gamma_box}
For every integer $n \ge 1$, $H_n \sim \mathrm{Gamma}(n, 1)$, and $L > 0$,
\begin{equation}
    \min\!\big\{\mathbb{P}(n \le H_n \le n + L),\; \mathbb{P}(n - L \le H_n \le n)\big\} \ge \frac{1}{5}\min\!\left(\frac{L}{\sqrt{n}},\, \frac{1}{2}\right).
\end{equation}
\end{lemma}

\begin{proof}
By Stirling's bound $n! \le 3\sqrt{n}\,n^n e^{-n}$, the Gamma$(n,1)$ density $f_n(x) = \frac{x^{n-1}e^{-x}}{(n-1)!}$ satisfies $f_n(n) \ge \frac{1}{3\sqrt{n}}$. For $n = 1$, $1 - e^{-L}$ and $e^{-(1-\min(L,1/2))} - e^{-1}$ both exceed $\frac{1}{5}\min(L, 1/2)$ directly. For $n \ge 2$ and $|t| \le \sqrt{n}/2$, elementary Taylor bounds ($\log(1+u) \ge u - u^2/2$ for $u \ge 0$ and $\log(1-u) \ge -u - u^2$ for $u \in [0, 1/2)$) give $\log\frac{f_n(n+t)}{f_n(n)} = (n-1)\log(1 + t/n) - t \ge -1/2$. Integrating over length $\min(L, \sqrt{n}/2)$ gives at least $\frac{e^{-1/2}}{3\sqrt{n}}\min(L, \sqrt{n}/2) \ge \frac{1}{5}\min(L/\sqrt{n}, 1/2)$.
\end{proof}

\begin{lemma}[$M$-Bin Tilted Dirichlet Lower Bound]
\label{lem:mbin_kinf}
Fix $\tilde{\tau} \in (0, 1)$, integer $M \ge 2$, $B \ge 1$, and $x_1, \dots, x_B \in [0, 1]$. Round each observation down to $\underline{x}_i = \frac{\min(\lfloor M x_i \rfloor, M-1)}{M} \in \{0, \frac{1}{M}, \dots, \frac{M-1}{M}\}$, with $d \le M$ distinct occupied bin values $v_1, \dots, v_d$ and counts $n_1, \dots, n_d \ge 1$ ($\sum_{j=1}^d n_j = B$). For $w \sim \Dir(1,\dots,1) \in \Delta^B$, let $q_B(x) \triangleq \mathbb{P}(\sum_{i=1}^B w_i x_i + w_{B+1} \ge \tilde{\tau})$. Then
\begin{equation}
    q_B(x) \ge q_B(\underline{x}) \ge c(M, \tilde{\tau})\,B^{-(M+2)/2}\,\exp\!\left(-B\,\mathcal{K}_{\mathrm{inf}}(\hat{\underline{P}}_B, \tilde{\tau})\right),
\end{equation}
where $c(M, \tilde{\tau}) > 0$ depends only on $(M, \tilde{\tau})$.
\end{lemma}

\begin{proof}
Monotonicity gives $q_B(x) \ge q_B(\underline{x})$. Aggregating identical bins via independent Gamma variables $H_j \sim \mathrm{Gamma}(n_j, 1)$ ($j = 1, \dots, d+1$, with $n_{d+1} = 1$ for the upper atom at $1$), we have $q_B(\underline{x}) = \mathbb{P}(S \ge 0)$ where
\[
    S \triangleq \sum_{j=1}^{d+1} a_j H_j, \qquad a_j = v_j - \tilde{\tau}\;\;(1 \le j \le d), \quad a_{d+1} = 1 - \tilde{\tau} > 0.
\]
If $\mathbb{E}[S] = \sum_{j=1}^{d+1} n_j a_j \ge 0$, restricting each $j \le d$ to $\{a_j(H_j - n_j) \ge 0,\, |H_j - n_j| \le 1/d\}$ and $\{H_{d+1} \ge 1\}$ forces $S \ge 0$, and Lemma~\ref{lem:gamma_box} yields $q_B(\underline{x}) \ge e^{-1}(10 M)^{-M} B^{-M/2}$.

Suppose now that $\sum_{j=1}^{d+1} n_j a_j < 0$. Let $\lambda_B \in \big(0, \frac{1}{1-\tilde{\tau}}\big)$ be the unique root of $\sum_{j=1}^{d+1} \frac{n_j a_j}{1 - \lambda_B a_j} = 0$, set $\theta_j = 1 - \lambda_B a_j > 0$, and define the exponentially tilted product measure $\mathbb{Q}$ under which $\tilde{H}_j \stackrel{\mathrm{ind}}{\sim} \mathrm{Gamma}(n_j, \theta_j)$ (so $\mathbb{E}_{\mathbb{Q}}[S] = 0$). Because $\theta_{d+1} < 1 \implies \log\theta_{d+1} < 0$, the log-likelihood ratio satisfies
\begin{equation}
    \log\frac{d\mathbb{Q}}{d\mathbb{P}} = \sum_{j=1}^{d+1} n_j\log\theta_j + \lambda_B S \le B\,\mathcal{K}_{\mathrm{inf}}(\hat{\underline{P}}_B, \tilde{\tau}) + \lambda_B S.
\end{equation}
Restrict to the box $\mathcal{B} = \bigcap_{j=1}^{d+1} \mathcal{B}_j$ where $\mathcal{B}_j \triangleq \big\{0 \le a_j(\tilde{H}_j - n_j/\theta_j) \le \frac{1}{\lambda_B(d+1)}\big\}$ (or $\mathcal{B}_j = \Omega$ if $a_j = 0$). On $\mathcal{B}$, we have $S \in [0, 1/\lambda_B]$, so $e^{-\lambda_B S} \ge e^{-1}$ and
\begin{equation}
    q_B(\underline{x}) \ge \exp\!\left(-1 - B\,\mathcal{K}_{\mathrm{inf}}(\hat{\underline{P}}_B, \tilde{\tau})\right) \prod_{j=1}^{d+1}\mathbb{Q}(\mathcal{B}_j).
\end{equation}
Since $\theta_j \tilde{H}_j \sim \mathrm{Gamma}(n_j, 1)$ under $\mathbb{Q}$, Lemma~\ref{lem:gamma_box} applies to each factor with normalized width $L_j = \frac{\theta_j}{\lambda_B |a_j|(d+1)}$:
\begin{align*}
    v_j < \tilde{\tau} &: \quad \theta_j = 1 + \lambda_B|a_j| > \lambda_B|a_j| \implies L_j > \frac{1}{d+1}, \\
    v_j \in (\tilde{\tau}, 1 - \tfrac{1}{M}] &: \quad \theta_j \ge 1 - \frac{1 - 1/M - \tilde{\tau}}{1 - \tilde{\tau}} = \frac{1}{M(1-\tilde{\tau})} \ge \frac{1}{M} \implies L_j > \frac{1}{M(d+1)}, \\
    j = d+1\;(n_{d+1} = 1) &: \quad \frac{1-\tilde{\tau}}{\theta_{d+1}} = \sum_{j=1}^d \frac{n_j(\tilde{\tau}-v_j)}{\theta_j} \le B \implies \theta_{d+1} \ge \frac{1-\tilde{\tau}}{B}, \quad L_{d+1} \ge \frac{1-\tilde{\tau}}{B(d+1)}.
\end{align*}
For the exponential variable $\theta_{d+1}\tilde{H}_{d+1} \sim \mathrm{Exp}(1)$, $\mathbb{Q}(\mathcal{B}_{d+1}) = e^{-1}(1 - e^{-L_{d+1}}) \ge \frac{e^{-1}}{2}\min(1, L_{d+1}) \ge \frac{e^{-1}(1-\tilde{\tau})}{2(M+1)B}$. Multiplying the $d + 1 \le M + 1$ lower bounds yields the result.
\end{proof}

\subsection{Proof of Theorem~\ref{thm:dpps_regret}}

\paragraph{Step 1 (Agrawal--Goyal coupling).}
Fix $a \ne a^\star$, threshold $\tau_a = \mu^\star - \frac{\Delta_a}{4} = \mu_a + \frac{3\Delta_a}{4}$, event $E_t^a = \{\tilde{\mu}_a(t) > \mu_a + \frac{\Delta_a}{2}\}$, and burn-in $\ell_a = \lceil \frac{80\log T}{\Delta_a^2}\rceil$. Let $A_t^{\mathrm{sub}} = \arg\max_{b \ne a^\star} \tilde{\mu}_b(t)$, $M_t = \tilde{\mu}_{A_t^{\mathrm{sub}}}(t)$, and $p_t^\star = \mathbb{P}(\tilde{\mu}_{a^\star}(t) \ge \tau_a \mid \mathcal{G}_{t-1})$. Because $\{A_t = a, (E_t^a)^c\} \subseteq \{A_t^{\mathrm{sub}} = a, M_t < \tau_a, \tilde{\mu}_{a^\star}(t) < \tau_a\}$ whereas $\{A_t^{\mathrm{sub}} = a, M_t < \tau_a, \tilde{\mu}_{a^\star}(t) \ge \tau_a\} \subseteq \{A_t = a^\star\}$, conditional independence across arms given $\mathcal{G}_{t-1}$ gives
\begin{equation}
    \mathbb{P}\!\left(A_t = a,\, (E_t^a)^c \;\middle|\; \mathcal{G}_{t-1}\right) \le \frac{1 - p_t^\star}{p_t^\star}\,\mathbb{P}\!\left(A_t = a^\star \;\middle|\; \mathcal{G}_{t-1}\right).
\end{equation}
Coupling arm~$a^\star$ to its i.i.d.\ reward and Vitter coin-flip tape $(R_{a^\star,k}, U_{a^\star,k})_{k\ge 1}$, at the $(s+1)$-th pull stopping time $\tau_{a^\star,s+1}$ we have $p_{\tau_{a^\star,s+1}}^\star = p_s^\star$ determined solely by $(R_{a^\star,1:s}, U_{a^\star,1:s})$, which gives
\begin{equation}
    \mathbb{E}[N_a(T)] \le \ell_a + \underbrace{\sum_{t=1}^T \mathbb{P}\!\left(A_t = a,\, E_t^a,\, N_a(t-1) \ge \ell_a\right)}_{\text{Term II}} + \underbrace{\sum_{s=0}^{T-1} \mathbb{E}\!\left[\frac{1 - p_s^\star}{p_s^\star}\right]}_{\text{Term I}}.
    \label{eq:canonical_regret_decomp}
\end{equation}

\paragraph{Step 2 (Bounding Term~II).}
Write $\bar{Y}_{a,B_t} = \bar{R}_{\mathcal{D}_a}$ and decompose
\begin{equation}
    \tilde{\mu}_a(t) - \mu_a = (1-W_{\mathrm{prior}})(\bar{Y}_{a,N_a} - \mu_a) + (1-W_{\mathrm{prior}})(\bar{Y}_{a,B_t} - \bar{Y}_{a,N_a}) + (1-W_{\mathrm{prior}})(\tilde{\mu}_{a,\mathrm{emp}}^{\mathrm{unc}} - \bar{Y}_{a,B_t}) + W_{\mathrm{prior}}(\tilde{\mu}_{a,\mathrm{prior}} - \mu_a).
\end{equation}
When $N_a \le B_{\mathrm{batch}}$, the second term vanishes and we split $\frac{\Delta_a}{2} = \frac{\Delta_a}{6} + 0 + \frac{\Delta_a}{6} + \frac{\Delta_a}{6}$; when $N_a > B_{\mathrm{batch}}$, we split $\frac{\Delta_a}{2} = \frac{\Delta_a}{6} + \frac{\Delta_a}{6} + \frac{\Delta_a}{9} + \frac{\Delta_a}{18}$:
\begin{enumerate}\itemsep=2pt\parsep=0pt
    \item \emph{Full-history mean deviation $\{A_t = a,\, N_a \ge \ell_a,\, |\bar{Y}_{a,N_a} - \mu_a| \ge \Delta_a/6\}$:} Re-indexing via the pull stopping times $\tau_{a,n+1}$ and applying Hoeffding's inequality gives $\sum_{n=\ell_a}^{T-1} 2e^{-n\Delta_a^2/18} \le \frac{36 e}{\Delta_a^2 T^4} = \mathcal{O}(1/\Delta_a^2)$.
    \item \emph{Reservoir subsampling deviation $\{A_t = a,\, N_a > B_{\mathrm{batch}},\, |\bar{Y}_{a,B_t} - \bar{Y}_{a,N_a}| \ge \Delta_a/6\}$:} Couple arm~$a$ to its i.i.d.\ tape $(R_{a,k}, U_{a,k})_{k\ge 1}$ ($U_{a,k} \sim \mathrm{Uniform}\{1,\dots,k\}$) and let $\mathcal{D}_a^{(n)}$ be the tape reservoir after $n$ pulls. Because $\{A_t = a\}$ increments $N_a$ by $1$, each $n \in \{\max(\ell_a, B_{\mathrm{batch}}+1), \dots, T-1\}$ occurs with $\{A_t = a\}$ at most once (at $t = \tau_{a,n+1}$, where $\mathcal{D}_a(t-1) = \mathcal{D}_a^{(n)}$). Conditioned on $R_{a,1:n}$ (marginalizing independent $U_{a,1:n}$), Vitter's Algorithm~R ensures $\mathcal{D}_a^{(n)}$ is an exact uniform without-replacement sample of size $B_{\mathrm{batch}}$ from $R_{a,1:n}$. Applying Serfling's inequality \citep{serfling1974probability} at each deterministic $n$ and summing over $n \le T-1$ yields at most $2 T e^{-B_{\mathrm{batch}}\Delta_a^2/18}$.
    \item \emph{Fresh step-$t$ Dirichlet and Beta draws:} Because $\bar{w}_{\mathrm{emp}}(t)$ and $W_{\mathrm{prior}}(t)$ are redrawn at every round, we condition on $\mathcal{G}_{t-1}$ and sum directly over $t \in \{1, \dots, T\}$. On $\{N_a(t-1) \ge \ell_a\}$, Lemmas~\ref{lem:dirichlet_chernoff} and~\ref{lem:beta_tails}(a) (using $|\tilde{\mu}_{a,\mathrm{prior}} - \mu_a| \le 1$) yield
    \begin{align*}
        B_t = N_a \ge \ell_a &: \quad 2\exp\!\left(-\frac{\ell_a \Delta_a^2}{36(1+\Delta_a^2/9)}\right) + 2^\alpha \exp\!\left(-\frac{\ell_a \Delta_a}{18}\right) \le \frac{2 + 2^\alpha}{T^2}, \\
        B_t = B_{\mathrm{batch}} &: \quad 2\exp\!\left(-\frac{B_{\mathrm{batch}}\Delta_a^2}{81(1+4\Delta_a^2/81)}\right) + 2^\alpha \exp\!\left(-\frac{B_{\mathrm{batch}}\Delta_a}{54}\right) \le (2 + 2^\alpha) e^{-B_{\mathrm{batch}}\Delta_a^2 / 85}.
    \end{align*}
    Summing over $t = 1, \dots, T$ gives $\text{Term~II} \le \mathcal{O}(1/\Delta_a^2) + (4 + 2^\alpha) T e^{-B_{\mathrm{batch}}\Delta_a^2 / 85}$.
\end{enumerate}

\paragraph{Step 3 (Bounding Term~I).}
Define the horizon-independent burn-in $s_0 \triangleq \max\!\big(\lceil \frac{180\log 4}{\Delta_a^2}\rceil,\, \lceil \frac{36(\alpha\log 2 + \log 4)}{\Delta_a}\rceil\big) \ge 6/\Delta_a$.
If $B_{\mathrm{batch}} < s_0$, Theorem~\ref{thm:dpps_anti_concentration} gives $p_s^\star \ge p_{\min}(s_0)$ for every $s \ge 0$, so
\[
    \sum_{s=0}^{T-1}\frac{1-p_s^\star}{p_s^\star} \le \frac{T}{p_{\min}(s_0)} \le \frac{e^{s_0\Delta_a^2/180}}{p_{\min}(s_0)}\,T\,e^{-B_{\mathrm{batch}}\Delta_a^2 / 180}.
\]

Suppose now that $B_{\mathrm{batch}} \ge s_0$. For $0 \le s < s_0$, Theorem~\ref{thm:dpps_anti_concentration} bounds the sum by $s_0 / p_{\min}(s_0) = \mathcal{O}(1)$. For $s \ge s_0$, the active reservoir size is $B = \min(B_{\mathrm{batch}}, s) \ge s_0$, and $\mathcal{D}_{a^\star}(s)$ is marginally an i.i.d.\ sample of size $B$ from $P_{a^\star}^\star$. Partition the tape space via $\mathcal{G}_s^{\mathrm{good}} \triangleq \{\bar{Y}_{a^\star,B} \ge \mu^\star - \Delta_a/12\}$:
\begin{itemize}\itemsep=2pt\parsep=0pt
    \item \emph{Well-concentrated reservoir ($\mathcal{G}_s^{\mathrm{good}}$):} Since $\mu^\star - \frac{3}{12}\Delta_a = \tau_a$, the event $\{\tilde{\mu}_{a^\star} < \tau_a\}$ requires either $\tilde{\mu}_{a^\star,\mathrm{emp}}^{\mathrm{unc}} - \bar{Y}_{a^\star,B} < -\frac{\Delta_a}{12}$ or $W_{\mathrm{prior}} > \frac{\Delta_a}{12}$. By Lemmas~\ref{lem:dirichlet_chernoff} and~\ref{lem:beta_tails}(a),
    \[
        1 - p_s^\star \le e^{-B\Delta_a^2 / 180} + 2^\alpha e^{-B\Delta_a / 36} \le \frac{1}{4} + \frac{1}{4} = \frac{1}{2} \implies \frac{1 - p_s^\star}{p_s^\star} \le 2 e^{-B\Delta_a^2 / 180} + 2^{\alpha+1} e^{-B\Delta_a / 36}.
    \]
    \item \emph{Downward-deviating reservoir ($(\mathcal{G}_s^{\mathrm{good}})^c$, probability $\le e^{-B\Delta_a^2 / 72}$):} Set $\eta_0 = \frac{\Delta_a}{24} \in (0, \frac{1}{24}]$. By Assumption~\ref{ass:support}(ii), $p_{\eta_0/2} \triangleq F_{0a^\star}([1 - \eta_0/2, 1]) > 0$, and on $\{\phi_1 \ge 1 - \eta_0/2,\, V_1' \ge 1 - \eta_0/2\}$ (probability at least $p_{\eta_0/2}(\eta_0/2)^\alpha$) we have $\tilde{\mu}_{a^\star,\mathrm{prior}} \ge 1 - \eta_0$. Rescaling $x_i = \frac{\min(\mathcal{D}_{a^\star,i}, 1-\eta_0)}{1-\eta_0} \in [0, 1]$ and $\tilde{\tau} = \frac{\tau_a}{1-\eta_0} < 1$, conditioning on $Y = \sum_{i=1}^B \bar{w}_{\mathrm{emp},i} x_i \in [0, 1]$ reduces $(1-W_{\mathrm{prior}})Y + W_{\mathrm{prior}} \ge \tilde{\tau}$ to $W_{\mathrm{prior}} \ge u(Y)$, where $u(Y) = \frac{\tilde{\tau}-Y}{1-Y} \le 1$ for $Y < 1$ and $u(1) = 0$. Comparing the $\mathrm{Beta}(\alpha, B)$ survival probability to $\mathrm{Beta}(1, B)$ via Lemma~\ref{lem:beta_tails}(b) when $u(Y) \in (0, 1]$---and noting that when $u(Y) \le 0$ both survival probabilities equal $1$ while $c_\alpha(B+1)^{-(1-\alpha)_+} \le 1$ (since $h(\alpha) = (\alpha-1)\log 2 - \log\Gamma(\alpha)$ has $h(1) = 0$ and $h'(\alpha) = \log 2 - \psi(\alpha) > \log 2 + \gamma_{\mathrm{E}} > 0$ on $(0, 1)$)---integrating over $Y$ gives
    \begin{equation}
        p_s^\star \ge p_{\eta_0/2}(\eta_0/2)^\alpha c_\alpha (B+1)^{-(1-\alpha)_+}\,q_B(x).
    \end{equation}
    Now $\tilde{\mu} = \mathbb{E}[x_1] \ge \frac{\mu^\star - \eta_0}{1 - \eta_0}$ implies $\delta_a = \tilde{\mu} - \tilde{\tau} \ge \frac{5}{24}\Delta_a$. Setting $M_a = \lceil 8/\delta_a \rceil$ gives $\underline{\delta}_a = \mathbb{E}[\underline{x}_1] - \tilde{\tau} \ge \frac{7}{8}\delta_a > \frac{\Delta_a}{6}$ and $B\underline{\delta}_a \ge s_0\frac{\Delta_a}{6} \ge 1$. Applying Lemmas~\ref{lem:mbin_kinf} and~\ref{lem:kinf_moment} on $\{\bar{\underline{x}}_B < \tilde{\tau}\}$ (noting $\frac{7}{8}\underline{\delta}_a^2 > \frac{1}{144}\Delta_a^2$), and Lemma~\ref{lem:mbin_kinf} with $\mathcal{K}_{\mathrm{inf}}(\hat{\underline{P}}_B, \tilde{\tau}) = 0$ plus Hoeffding on $(\mathcal{G}_s^{\mathrm{good}})^c \cap \{\bar{\underline{x}}_B \ge \tilde{\tau}\}$, yields
    \begin{equation}
        \mathbb{E}\!\left[\frac{1}{p_s^\star}\,\mathbb{I}\big\{(\mathcal{G}_s^{\mathrm{good}})^c\big\}\right] \le C_a'\,B^{(M_a+2)/2 + (1-\alpha)_+}\,e^{-B\Delta_a^2 / 110} \le \tilde{C}_a\,e^{-B\Delta_a^2 / 144}.
    \end{equation}
\end{itemize}
Summing $s \in [s_0, \min(B_{\mathrm{batch}}, T-1)]$ contributes $\mathcal{O}(1)$, while summing $s \in [B_{\mathrm{batch}}+1, T-1]$ ($B = B_{\mathrm{batch}}$) contributes at most $C_{\mathrm{I},2,a}\,T\,e^{-B_{\mathrm{batch}}\Delta_a^2 / 180}$. Multiplying by $\Delta_a$ and summing over $a \ne a^\star$ gives~\eqref{eq:finite_batch_regret_bound}. \hfill $\blacksquare$

\section{PROOF OF PROPOSITION 4: CONTROL-VARIATE RESERVOIR PROPERTIES}
\label{app:proof_cv}

\paragraph{Part (a) (Unbiasedness and conditional variance).}
Since $\mathbb{E}[\bar{w}_{\mathrm{emp},i}] = 1/B_t$ and $\sum_{i=1}^{B_t}(\mathcal{D}_{a,i} - \bar{R}_{\mathcal{D}_a}) = 0$, we have $\mathbb{E}[\tilde{\mu}_{a,\mathrm{emp}}^{\mathrm{CV}}(t) \mid \mathcal{G}_{t-1}] = \bar{Y}_a$. For $B_t \ge 2$, the $\Dir(1,\dots,1)$ covariances $\Var(\bar{w}_{\mathrm{emp},i}) = \frac{B_t - 1}{B_t^2(B_t + 1)}$ and $\mathrm{Cov}(\bar{w}_{\mathrm{emp},i}, \bar{w}_{\mathrm{emp},k}) = -\frac{1}{B_t^2(B_t + 1)}$ ($i \ne k$) applied to $d_i = \mathcal{D}_{a,i} - \bar{R}_{\mathcal{D}_a}$ ($\sum_i d_i = 0$) give
\begin{equation}
    \Var\!\left(\tilde{\mu}_{a,\mathrm{emp}}^{\mathrm{CV}}(t) \;\middle|\; \mathcal{G}_{t-1}\right) = \frac{B_t}{N_a} \cdot \frac{1}{B_t(B_t + 1)}\sum_{i=1}^{B_t} d_i^2 = \frac{B_t - 1}{N_a(B_t + 1)}\,s_{\mathcal{D}_a}^2,
\end{equation}
where $s_{\mathcal{D}_a}^2 = \frac{1}{B_t - 1}\sum_{i=1}^{B_t} d_i^2$. Because Vitter's reservoir is a uniform without-replacement sample from $\mathcal{H}_{a,t-1}$, $\mathbb{E}[s_{\mathcal{D}_a}^2 \mid \mathcal{H}_{a,t-1}] = s_{a,N_a}^2$.

\paragraph{Part (b) (Sharper suboptimal concentration).}
In CV mode, $\tilde{\mu}_a(t) - \mu_a = (1 - W_{\mathrm{prior}})(\bar{Y}_{a,N_a} - \mu_a) + (1 - W_{\mathrm{prior}})(\tilde{\mu}_{a,\mathrm{emp}}^{\mathrm{CV}} - \bar{Y}_{a,N_a}) + W_{\mathrm{prior}}(\tilde{\mu}_{a,\mathrm{prior}} - \mu_a)$ eliminates the reservoir mean error $\bar{Y}_{a,B_t} - \bar{Y}_{a,N_a}$ altogether. Splitting $\frac{\Delta_a}{2} = \frac{\Delta_a}{6} + \frac{\Delta_a}{6} + \frac{\Delta_a}{6}$: Hoeffding's inequality on $\bar{Y}_{a,N_a} - \mu_a$ sums over $n \ge \ell_a^{\mathrm{CV}}$ to $\mathcal{O}(1/\Delta_a^2)$; Lemma~\ref{lem:dirichlet_chernoff} gives $\mathbb{P}(|\tilde{\mu}_{a,\mathrm{emp}}^{\mathrm{CV}} - \bar{Y}_{a,N_a}| \ge \Delta_a/6 \mid \mathcal{G}_{t-1}) \le 2 e^{-N_a \Delta_a^2 / 180} \le \frac{2}{T^2}$ for $N_a \ge \ell_a^{\mathrm{CV}} = \lceil \frac{360\log T}{\Delta_a^2}\rceil$, summing over $t \le T$ to $\frac{2}{T}$; and Lemma~\ref{lem:beta_tails}(a) bounds $\mathbb{P}(W_{\mathrm{prior}}|\tilde{\mu}_{a,\mathrm{prior}} - \mu_a| \ge \Delta_a/6 \mid \mathcal{G}_{t-1}) \le 2^\alpha e^{-B_t \Delta_a / 18}$, summing over $t \le T$ to $\frac{2^\alpha}{T} + 2^\alpha T e^{-B_{\mathrm{batch}}\Delta_a / 18}$.

\paragraph{Part (c) (Polynomial lower bound for $W_{\mathrm{prior}} \sim \mathrm{Beta}(1, N_a)$ at fixed $B_{\mathrm{batch}}$).}
Consider Arm~1 $\sim \mathrm{Bernoulli}(0.85)$, deterministic Arm~2 $= 0.80$ ($\Delta = 0.05$), $\alpha = 1$, $F_{01} = \delta_1$ ($\tilde{\mu}_{1,\mathrm{prior}} \equiv 1$), fixed $B_{\mathrm{batch}} \ge 1$, and $W_{\mathrm{prior}} \sim \mathrm{Beta}(1, N_1)$. Fix $y = 0.7530 \in (0, 0.80)$, write $\delta_s \triangleq \sqrt{B_{\mathrm{batch}}/s}$, and set
\begin{equation}
    s_T \triangleq \left\lceil \frac{\log(2T)}{\log((1 - y)/0.20)} + C_B \sqrt{\log T}\right\rceil,
\end{equation}
with constant $C_B > 0$ chosen so that $\delta_{s_T} < 0.80 - y$ and $\big(\frac{0.20}{1 - y - \delta_{s_T}}\big)^{s_T} \le \frac{1}{2T}$ for all sufficiently large $T$. Because $|\sum_{i=1}^{B_t}\bar{w}_{\mathrm{emp},i}(\mathcal{D}_{1,i} - \bar{R}_{\mathcal{D}_1})| \le 1$ holds deterministically for \emph{every} reservoir $\mathcal{D}_1$, at pull count $N_1 = s_T$ on the tape event $\mathcal{E}_y = \{\bar{Y}_{1,s_T} \le y\}$ we have $\tilde{\mu}_{1,\mathrm{emp}}^{\mathrm{CV}}(t) \le y + \delta_{s_T} < 0.80$. Consequently,
\[
    \{\tilde{\mu}_1(t) \ge 0.80\} \subseteq \left\{W_{\mathrm{prior}} \ge \frac{0.80 - y - \delta_{s_T}}{1 - y - \delta_{s_T}}\right\},
\]
which has probability $\big(\frac{0.20}{1 - y - \delta_{s_T}}\big)^{s_T} \le \frac{1}{2T}$. Union-bounding over $t \in \{1, \dots, T\}$ via tape independence gives $\mathbb{P}(N_1(T) > s_T \mid \mathcal{E}_y) \le \frac{1}{2}$. By Stirling's binomial lower bound,
\begin{equation}
    \mathbb{P}(\mathcal{E}_y) = \Omega\!\left(s_T^{-1/2}\exp\big(-s_T\,\mathrm{kl}(y, 0.85)\big)\right) = \Omega\!\left(T^{-\kappa(y)} e^{-C'\sqrt{\log T}} / \sqrt{\log T}\right),
\end{equation}
where $\kappa(0.7530) = \frac{\mathrm{kl}(0.7530, 0.85)}{\log(0.2470/0.20)} \approx 0.15137$, so $1 - \kappa(0.7530) \approx 0.84863 > 0.8486$ strictly absorbs $e^{-C'\sqrt{\log T}}$ and yields $\mathbb{E}[R(T)] \ge \frac{1}{2}\mathbb{P}(\mathcal{E}_y)\Delta(T - s_T) = \Omega\big(T^{0.8486}/\sqrt{\log T}\big)$. Finally, for persistent-reservoir CV with $W_{\mathrm{prior}} \sim \mathrm{Beta}(1, B_t)$, at $B_{\mathrm{batch}} = 32, s = 64, \mu^\star = 0.85, \tau_2 = 0.8375$, the joint state $(\bar{Y}_{64} = 39/64, \bar{R}_{\mathcal{D}} = 24/32)$ limits the upward fluctuation ceiling $1 - \bar{R}_{\mathcal{D}} = 0.25$, giving conditional contribution $\mathbb{P}(\text{state})\frac{1-p^\star}{p^\star} \approx 20.57$ (finite-$B$ exponent $+0.0945$ at $B_{\mathrm{batch}} = 32$, asymptotic rate limit $+0.2130$ along $s = 2B_{\mathrm{batch}}$), which is why an unconditional persistent-reservoir CV Term-I bound remains open. \hfill $\blacksquare$

\section{PROOF OF COROLLARY 5 AND GAUSSIAN PRIOR TAIL RATE}
\label{app:proof_cor1}

\begin{proof}
Under Assumption~\ref{ass:support}(i)--(ii), substituting $B_{\mathrm{batch}} \ge \frac{180}{\Delta_{\min}^2}\log\!\big(\frac{\max_{b \ne a^\star} C_{2,b}\,T}{\Delta_{\min}}\big)$ into~\eqref{eq:finite_batch_regret_bound} bounds each leakage term (using $\Delta_a \ge \Delta_{\min}$) by $C_{2,a} T \Delta_a \frac{\Delta_{\min}}{C_{2,a} T} = \Delta_a \Delta_{\min} = \mathcal{O}(1)$, leaving $R(T) \le \sum_{a \ne a^\star} \frac{80\log T}{\Delta_a} + \mathcal{O}(1)$.

When $F_{0a} = \mathcal{N}(m_0, v_0)$ is unbounded, consider independent $W \sim \mathrm{Beta}(1, n)$ and $\phi \sim \mathcal{N}(0, v_0)$:
\begin{equation}
    \mathbb{P}(W\phi \ge \epsilon) = \int_0^1 n(1-w)^{n-1} Q\!\left(\frac{\epsilon}{w\sqrt{v_0}}\right)dw.
\end{equation}
Balancing the exponent $-n w - \frac{\epsilon^2}{2 v_0 w^2}$ via Laplace's saddle-point method gives $w^\star = (\epsilon^2 / (n v_0))^{1/3}$ and $\log \mathbb{P}(W\phi \ge \epsilon) = -\frac{3}{2}(n\epsilon / \sqrt{v_0})^{2/3}(1 + o(1))$. Driving this prior tail below $1/T^2$ requires $n \gtrsim \frac{\sqrt{v_0}(\log T)^{3/2}}{\Delta_a}$ pulls, adding $\mathcal{O}\big(K\sqrt{v_0}(\log T)^{3/2}\big)$ to cumulative regret. (For gap-free minimax bounds against $\Delta_a = \Theta(\sqrt{K\log T / T})$, suppressing Term-II leakage requires $B_{\mathrm{batch}} = \Omega(T/K)$ uncentered or $\Omega(\sqrt{T\log T / K})$ in CV mode, together with a gap-independent Term-I prefactor as established for $\alpha = 1, F_0 = \delta_1$ by \citet{riou2020bandit}.)
\end{proof}

\section{ASYMPTOTIC COMPLEXITY SUMMARY}
\label{app:runtime_analysis}

Table~\ref{tab:complexity_comparison} summarizes the per-round time, cumulative compute over $T$ steps, buffer memory, and frequentist regret behavior of the posterior sampling methods compared in Section~\ref{sec:experiments}.

\begin{table}[ht]
\centering
\caption{Asymptotic time complexity, memory footprint, and frequentist regret across $K$-armed bandit algorithms.}
\label{tab:complexity_comparison}
\resizebox{\textwidth}{!}{%
\begin{tabular}{lcccc}
\toprule
\textbf{Algorithm} & \textbf{Per-Step Time} & \textbf{Cumulative Time ($T$ Steps)} & \textbf{Buffer Memory} & \textbf{Frequentist Regret Regime} \\
\midrule
Full-History DPPS \citep{vashishtha2025leveraging} & $\mathcal{O}(K \cdot t)$ & $\mathcal{O}(K \cdot T^2)$ & $\mathcal{O}(K \cdot T)$ & Logarithmic $\mathcal{O}(\log T)$ \\
NPTS \citep{riou2020bandit} & $\mathcal{O}(K \cdot t)$ & $\mathcal{O}(K \cdot T^2)$ & $\mathcal{O}(K \cdot T)$ & $\mathcal{O}(\log T)$ if $B \ge r_{\max}$; $\Omega(T)$ if $B < r_{\max}$ \\
Laplace-TS \citep{chapelle2011empirical, phan2019thompson} & $\mathcal{O}(K \cdot I_{\mathrm{opt}})$ & $\mathcal{O}(K \cdot T \cdot I_{\mathrm{opt}})$ & $\mathcal{O}(K)$ & $\Omega(T)$ on local curvature traps (Thm.~\ref{thm:laplace_failure}) \\
\textbf{Approximated DPPS (Ours)} & $\mathbf{\mathcal{O}(K(B_{\mathrm{batch}} + K_{\mathrm{prior}})) = \mathcal{O}(1)}$ & $\mathbf{\mathcal{O}(K \cdot T)}$ & $\mathbf{\mathcal{O}(K \cdot B_{\mathrm{batch}})}$ & \textbf{Logarithmic $\mathcal{O}(\log T)$} (Cor.~\ref{cor:batch_logarithmic}) \\
Conjugate Gaussian-TS & $\mathcal{O}(K)$ & $\mathcal{O}(K \cdot T)$ & $\mathcal{O}(K)$ & Misspecified on skewed/heavy tails \\
\bottomrule
\end{tabular}%
}
\end{table}

\clearpage
\section{PROCEDURAL PSEUDOCODE FOR APPROXIMATED DPPS}
\label{app:algorithm_dpps}

Algorithm~\ref{alg:approximated_dpps} gives the complete constant-time execution loop of Approximated DPPS, matching our Python evaluation code line for line.

\begin{algorithm}[ht!]
\caption{Constant-Time Approximated DPPS with Vitter $\mathcal{O}(B_{\mathrm{batch}})$ Reservoir and Finite Stick Truncation}
\label{alg:approximated_dpps}
\begin{algorithmic}[1]
\State \textbf{Input:} Arms $K$, concentration $\alpha > 0$, base measures $\{F_{0a}\}_{a=1}^K$, reservoir capacity $B_{\mathrm{batch}} \ge 1$, truncation depth $K_{\mathrm{prior}} \ge 1$, estimator mode $\in \{\textsc{ControlVariate}, \textsc{Uncentered}\}$.
\State Initialize pull counts $N_a \leftarrow 0$, running sums $S_a \leftarrow 0$, and fixed-capacity reservoirs $\mathcal{D}_a \in \mathbb{R}^{B_{\mathrm{batch}}}$ for all $a \in \{1, \dots, K\}$.
\For{$t = 1, 2, \dots, T$}
    \For{each arm $a \in \{1, \dots, K\}$}
        \State $B_t \leftarrow \min(B_{\mathrm{batch}}, N_a)$.
        \State Sample $K_{\mathrm{prior}}$ synthetic prior atoms: $\phi_{a,1}, \dots, \phi_{a,K_{\mathrm{prior}}} \stackrel{\mathrm{iid}}{\sim} F_{0a}$.
        \State Draw truncated $\mathrm{GEM}(\alpha)$ sticks: $V_j' \stackrel{\mathrm{iid}}{\sim} \mathrm{Beta}(1, \alpha)$ for $j = 1, \dots, K_{\mathrm{prior}}-1$, and set $V_{K_{\mathrm{prior}}}' \leftarrow 1$.
        \State Set $\bar{w}_{\mathrm{prior},j} \leftarrow V_j' \prod_{l < j}(1 - V_l')$ for $j = 1, \dots, K_{\mathrm{prior}}$, and $\tilde{\mu}_{a,\mathrm{prior}}(t) \leftarrow \sum_{j=1}^{K_{\mathrm{prior}}} \bar{w}_{\mathrm{prior},j} \phi_{a,j}$.
        \If{$B_t == 0$}
            \State $\tilde{\mu}_a(t) \leftarrow \tilde{\mu}_{a,\mathrm{prior}}(t)$.
        \Else
            \State Draw total prior mass $W_{\mathrm{prior}} \sim \mathrm{Beta}(\alpha, B_t)$ and empirical weights $\bar{w}_{\mathrm{emp}} \sim \mathrm{Dirichlet}(1, \dots, 1)$ on $\Delta^{B_t - 1}$.
            \If{$\text{mode} == \textsc{ControlVariate}$}
                \State $\bar{Y}_a \leftarrow S_a / N_a$, \quad $\bar{R}_{\mathcal{D}_a} \leftarrow \frac{1}{B_t}\sum_{i=1}^{B_t} \mathcal{D}_{a,i}$.
                \State $\tilde{\mu}_{a,\mathrm{emp}}(t) \leftarrow \bar{Y}_a + \sqrt{\frac{B_t}{N_a}}\sum_{i=1}^{B_t} \bar{w}_{\mathrm{emp},i}\big(\mathcal{D}_{a,i} - \bar{R}_{\mathcal{D}_a}\big)$.
            \Else
                \State $\tilde{\mu}_{a,\mathrm{emp}}(t) \leftarrow \sum_{i=1}^{B_t} \bar{w}_{\mathrm{emp},i}\,\mathcal{D}_{a,i}$.
            \EndIf
            \State $\tilde{\mu}_a(t) \leftarrow (1 - W_{\mathrm{prior}})\,\tilde{\mu}_{a,\mathrm{emp}}(t) + W_{\mathrm{prior}}\,\tilde{\mu}_{a,\mathrm{prior}}(t)$.
        \EndIf
    \EndFor
    \State Select arm $A_t = \arg\max_{a \in \{1, \dots, K\}} \tilde{\mu}_a(t)$ (ties broken deterministically), observe reward $r_t \sim P^\star_{A_t}$.
    \State $N_{A_t} \leftarrow N_{A_t} + 1$, \quad $S_{A_t} \leftarrow S_{A_t} + r_t$.
    \If{$N_{A_t} \le B_{\mathrm{batch}}$}
        \State $\mathcal{D}_{A_t, N_{A_t}} \leftarrow r_t$.
    \Else
        \State Draw $J \sim \mathrm{Uniform}\{1, \dots, N_{A_t}\}$; \textbf{if} $J \le B_{\mathrm{batch}}$ \textbf{then} $\mathcal{D}_{A_t, J} \leftarrow r_t$ \quad (Vitter's Algorithm~R).
    \EndIf
\EndFor
\end{algorithmic}
\end{algorithm}

\end{document}